%% file: colm2024_conference.tex
\ifdefined\pdfminorversion
  \ifnum\pdfminorversion<7 \pdfminorversion=7\relax\fi
\fi
\PassOptionsToPackage{table}{xcolor}
\documentclass[dvipsnames]{article}
\usepackage{colm2024_conference}

\usepackage{booktabs}
\usepackage{enumitem}
\usepackage{float}
\usepackage{graphicx}
\usepackage{amsmath}
\usepackage[utf8]{inputenc}
\usepackage[T1]{fontenc}
\usepackage{caption}
\usepackage{subcaption}
\usepackage{multirow}
\usepackage{tabularx}
\usepackage[skins,breakable]{tcolorbox}
\usepackage{xurl}
\usepackage{bm}

\DeclareFontSeriesDefault[sf]{bf}{bx}

\providecommand{\ghlink}{https://github.com/LOGOS-Hub/}

\newcommand*\justify{%
  \fontdimen2\font=0.4em%
  \fontdimen3\font=0.2em%
  \fontdimen4\font=0.1em%
  \fontdimen7\font=0.1em%
  \hyphenchar\font=`\-%
}

\renewcommand{\texttt}[1]{%
  \begingroup
  \ttfamily
  \begingroup\lccode`~=`/\lowercase{\endgroup\def~}{/\discretionary{}{}{}}%
  \begingroup\lccode`~=`[\lowercase{\endgroup\def~}{[\discretionary{}{}{}}%
  \begingroup\lccode`~=`.\lowercase{\endgroup\def~}{.\discretionary{}{}{}}%
  \catcode`/=\active\catcode`[=\active\catcode`.=\active
  \justify\scantokens{#1\noexpand}%
  \endgroup
}

\newcommand\blfootnote[1]{%
  \begingroup
  \renewcommand\thefootnote{}\footnote{#1}%
  \addtocounter{footnote}{-1}%
  \endgroup
}

\definecolor{darkorange}{RGB}{255, 140, 0}
\definecolor{uclablue_old}{rgb}{0.15, 0.45, 0.68}
\hypersetup{
    breaklinks,
    citecolor=uclablue_old,
    colorlinks=true,
}

\title{%
\begin{tabular}[t]{l}
  \parbox[t]{0.8\textwidth}{\centering
    LOGOS v1.5: Integrating Scientific and Natural Languages in a Unified Foundation Model
  }
\end{tabular}
}

\author{
Yurou Liu\textsuperscript{*,1,2}, Mingyang Li\textsuperscript{*,{\fontfamily{ptm}\selectfont\textdagger},1}, Kun Fu\textsuperscript{1}, Yunzhi Yao\textsuperscript{1}, Yong He\textsuperscript{1}, Haiyang Bian\textsuperscript{1},\\
Yiming Dong\textsuperscript{1}, Bing Su\textsuperscript{2}, Ji-Rong Wen\textsuperscript{2}, Jieping Ye\textsuperscript{1}, Zheng Wang\textsuperscript{1}\\
\textsuperscript{1}Alibaba Token Hub, Alibaba Group\\
\textsuperscript{2}Gaoling School of Artificial Intelligence, Renmin University of China
}

\newcommand{\LOGOSv}{\textbf{LOGOS v1.5}}

\begin{document}

\maketitle

\blfootnote{\noindent\footnotesize
\begin{tabular}[t]{@{}l@{}}
\textsuperscript{*}Equal Contribution. \quad \textsuperscript{{\fontfamily{ptm}\selectfont\textdagger}}LOGOS project leader.\\
This work was completed at Token Foundry, Alibaba Token Hub.
\end{tabular}
}

\begin{abstract}
In LOGOS v1, we introduced an autoregressive scientific modeling paradigm based on a unified scientific grammar, achieving cross-domain generation within a shared discrete space and taking a pioneering step toward general-purpose scientific foundation models. Continuing this paradigm, we present \LOGOSv{}, extending purely scientific-language generation into a unified scientific foundation model that deeply integrates scientific and natural languages, while incorporating DNA and RNA modalities upstream to span an interdisciplinary spectrum from genetic information transfer and biomacromolecular interactions to chemical reactions and crystalline materials. Organized around cross-language integration and native single-language modeling, \LOGOSv{} establishes a unified training strategy through structured coupling and systematic empirical studies, advancing scientific language beyond a static representation carrier into an explicit reasoning medium that connects natural-language intent with precise scientific problem solving. Across three complementary dimensions---scientific language, natural-language scientific, and general language tasks, \LOGOSv{} achieves comprehensive gains over LOGOS v1 on native scientific benchmarks and substantially outperforms general-purpose large language model (LLM) baselines on natural-language scientific tasks, while reliably preserving its base model's general linguistic and reasoning capabilities. These results demonstrate that deep native scientific modeling, natural-language scientific interaction, and strong general intelligence can coexist within a single autoregressive framework, offering an empirical pathway toward closely integrating scientific foundation models with LLMs and advancing general scientific intelligence.
\end{abstract}
\par\vspace{1mm}
\noindent\begin{minipage}{\linewidth}
  \captionsetup{type=figure,skip=5pt}
  \centering
  \makebox[\linewidth][c]{%
    \hspace*{-2mm}\includegraphics[width=164mm]{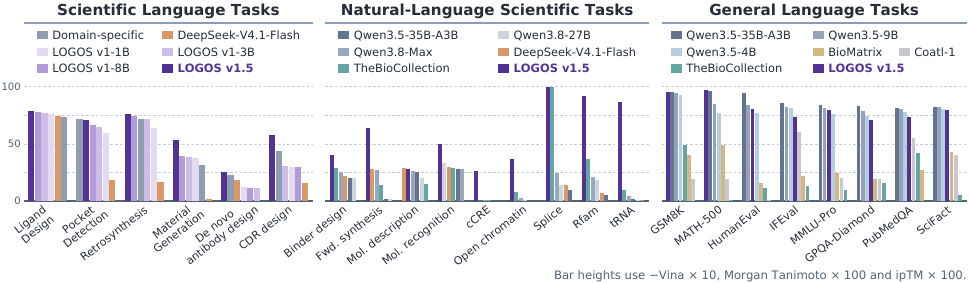}\hspace*{2mm}%
  }
  \caption{Benchmark performance of LOGOS v1.5.}
  \label{fig:benchmark-overview}
\end{minipage}\par

\clearpage
\makeatletter
\def\addcontentsline#1#2#3{%
  \addtocontents{#1}{\protect\contentsline{#2}{#3}{\thepage}{\@currentHref}}%
}
\makeatother
\setcounter{tocdepth}{3}
\tableofcontents
\clearpage

\input{LOGOS/Introduction}
\input{LOGOS/Method}
\input{LOGOS/Evaluation}

\input{LOGOS/Conclusion_Future_work}

\clearpage
\bibliography{biblio}
\bibliographystyle{colm2024_conference}

\appendix
\section*{Appendix}
\addcontentsline{toc}{section}{Appendix}
\input{LOGOS/appendix}
\end{document}

%% file: LOGOS/Introduction.tex
\section{Introduction}
\label{sec:introduction}

In recent years, artificial intelligence (AI) has made remarkable strides in advancing scientific discovery across a wide range of disciplines~\citep{wang2023scientific,abramson2024accurate,bodnar2025foundation,hayes2025simulating}. These advances have been accompanied by the emergence of numerous domain-specific models tailored to different scientific tasks, with representation learning based on BERT-style architectures becoming a particularly influential paradigm~\citep{DBLP:conf/naacl/DevlinCLT19}. By pre-training on large-scale, domain-specific data, these models learn transferable representations that enable a single pre-trained model to be fine-tuned for a variety of downstream tasks within the same domain~\citep{DBLP:conf/iclr/ZhouGDZXWZK23,zhou2025protclip,DBLP:journals/corr/abs-2503-04362,he2025generalized}. With recent breakthroughs in generative modeling, AI has been driving the natural sciences from traditional understanding and prediction~\citep{jumper2021highly,schwaller2019molecular,merchant2023scaling} toward a new paradigm centered on generation and design~\citep{sanchez2018inverse,watson2023novo,zeni2025generative,wu2025generator,liu2026drugtrail}.

In our earlier work, LOGOS v1~\citep{logos2026}, we introduced a multi-domain autoregressive generative framework grounded in a unified scientific grammar, encoding proteins, antibodies, small molecules, chemical reactions, crystalline materials, and their spatial interfaces within a shared discrete vocabulary. Through unified scientific grammar, tokenization of spatial interactions, and form--objective alignment, LOGOS v1 demonstrated the feasibility of purely sequential autoregressive scientific generation across domains without explicit three-dimensional atomic coordinates or geometric neural networks, while underscoring the potential of pre-training directly on native scientific sequences. Our experience with LOGOS v1 also suggests that the future of AI for Science (AI4S) may lie in deeper alignment between scientific foundation models and large language models (LLMs). Sharing architectures, training paradigms, and inference infrastructure could make foundation models a new entry point for AI4S without requiring a separate technology stack for scientific applications. Notably, recent empirical findings on frontier general-purpose large language models show that models such as Claude Opus 5.5 and Claude Fable 5.2 likewise exhibit strong next-residue continuation on sparsely documented protein families~\citep{tu2026claudeprotein}, suggesting that direct modeling of native scientific sequences is emerging as a shared trajectory among frontier foundation models---closely aligned with the native scientific sequence pre-training paradigm established since LOGOS v1.

Although LOGOS v1 took a pioneering step toward unified scientific foundation models, operating as a purely scientific-language generative paradigm still leaves two key boundaries to address. First, LOGOS v1 lacks a natural-language interaction interface: it can neither interpret research objectives, physicochemical constraints, and literature context expressed in natural language, nor produce scientific responses readily readable by human researchers. Second, nucleic-acid modalities at the upstream end of biological genetic information flow were not yet incorporated into the unified scientific grammar, leaving a gap in spanning the full scientific spectrum from genes and transcripts to proteins, small molecules, and materials.

Bridging these boundaries within a single foundation model, however, cannot be achieved by simply appending natural-language text and additional modalities. On the one hand, exploratory studies in LOGOS v1 revealed that directly mixing general natural-language corpora during continued pre-training at compact scales of 0.6B to 3B consistently degraded scientific task performance~\citep{logos2026}, reflecting representational competition and modality differences under constrained capacity~\citep{gu2024cmr,hart2026protein}. On the other hand, in natural-language interaction scenarios, fine-grained scientific information such as molecular structures, spatial interfaces, and transformation pathways is often scattered across unstructured prose~\citep{fan2024openchemie,badal2015text,li2024relation}; without an explicit reasoning mechanism operating within the scientific language space, models struggle to bridge natural-language intent with precise cross-modal scientific problem solving. To address these challenges, we present \LOGOSv{}, built upon the larger-capacity Qwen3.5-35B-A3B backbone~\citep{qwen35modelcard2026}, evolving the framework from a purely scientific-language generative paradigm into a unified scientific foundation model supporting understanding, reasoning, and generation across both scientific and natural languages, while preserving the core modeling principles of LOGOS v1 and extending upstream to DNA and RNA modalities to span genetic information flow.

To realize this unified modeling objective, we systematically design both the data organization and the training pipeline. On the data side, we structure the continued pre-training corpus into four complementary streams across two dimensions---cross-language integration and native single-language modeling: starting from native scientific corpora and natural-language scientific text in opposite directions, we couple natural-language prompts, \texttt{<LOGOS>} scientific-language reasoning, and readable answers within a uniform three-segment format, while independently retaining general-domain corpora and native scientific corpora inherited from LOGOS v1 to preserve general linguistic reasoning and intrinsic scientific sequence distributions, respectively. On the training and empirical side, we conduct six systematic exploratory studies examining model scaling, cross-language corpus balance, the role of native scientific sequences, cross-language knowledge transfer, explicit scientific-language reasoning, and scientific self-distillation, establishing a unified two-stage training pipeline---continued pre-training and joint post-training---that elevates scientific language from a static representation carrier into an explicit reasoning medium for structured scientific inference.

In summary, the main contributions of this work are as follows:

\begin{enumerate}[leftmargin=*,itemsep=3pt]
    \item \textbf{Extending LOGOS from a purely scientific-language generative paradigm into a unified foundation model integrating scientific and natural languages.} Based on the unified scientific grammar, tokenization of spatial interactions, and form--objective alignment of LOGOS v1, \LOGOSv{} incorporates nucleic-acid modalities upstream to span genetic information transfer, biomacromolecular interactions, chemical reactions, and crystalline materials continuously, establishing unified capabilities across scientific understanding, reasoning, and generation.

    \item \textbf{Designing a balanced four-stream data framework and an explicit scientific-language reasoning mechanism.} We construct a continued pre-training corpus combining bidirectional cross-language coupled streams with independent general-domain and native scientific streams, aligning both languages in a shared discrete vocabulary via a uniform three-segment structure; we further demonstrate that scientific language serves not only as a static representation carrier but also as an explicit reasoning medium that directly improves cross-domain scientific problem solving.

    \item \textbf{Conducting comprehensive evaluation across three complementary capability dimensions to demonstrate the coexistence of scientific expertise and general intelligence.} Expanding evaluation beyond the native scientific benchmarks of LOGOS v1, we assess \LOGOSv{} across scientific language tasks, natural-language scientific tasks, and general language tasks: \LOGOSv{} achieves comprehensive improvements over the LOGOS v1 series and outperforms specialist and general baselines across six domain scientific tasks, leads general-purpose large language model baselines by a wide margin across nine natural-language scientific tasks, and approaches the Qwen3.5-35B-A3B base model while substantially outperforming other representative scientific foundation models across eight general language benchmarks, demonstrating that deep scientific competence and general linguistic intelligence can coexist within a single autoregressive foundation model.
\end{enumerate}

%% file: LOGOS/Method.tex
\section{Method}
\label{sec:method}

\subsection{Data Construction}
\label{sec:data}

\begin{figure}[!t]
    \centering
    \includegraphics[width=\linewidth]{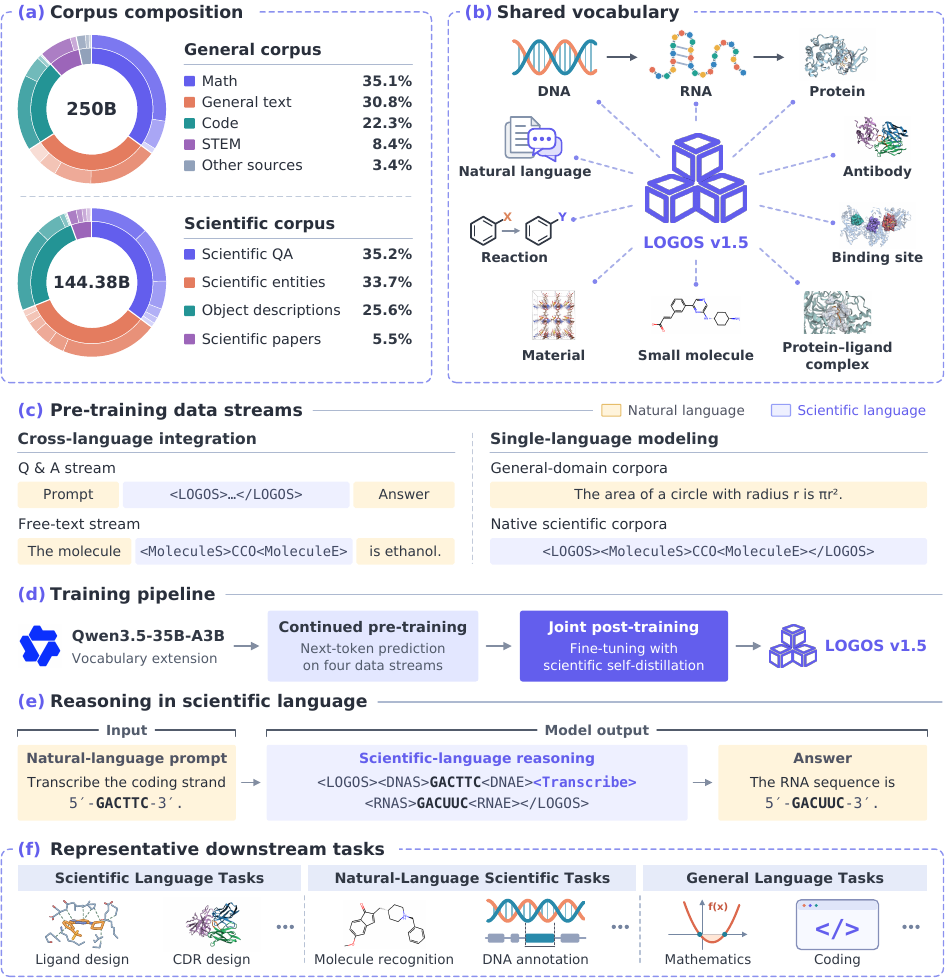}
    \caption{Overview of \LOGOSv{}. Integrating large-scale general and scientific corpora, \LOGOSv{} unifies natural language with multidisciplinary scientific modalities within a shared discrete vocabulary. These corpora are organized into four complementary streams across cross-language integration and single-language modeling, training the model through a two-stage pipeline combining continued pre-training with joint post-training incorporating scientific self-distillation. Together, this framework enables \LOGOSv{} to use scientific language inside \texttt{<LOGOS>...</LOGOS>} as an explicit reasoning medium connecting natural-language prompts with readable answers, supporting unified capabilities across scientific language tasks, natural-language scientific tasks, and general language tasks.}
    \label{fig:logos15-overview}
\end{figure}

In LOGOS v1, we encoded seven scientific modalities into a shared discrete space via a unified scientific grammar, demonstrating the feasibility of purely sequential autoregressive scientific generation~\citep{logos2026}. However, real-world scientific inquiry requires both formal scientific language to precisely represent molecular and biological structures and natural language to pose research questions, specify constraints, and interpret conclusions~\citep{liu2023multimodal,dai2026programmable,fang2024mol}. To this end, \LOGOSv{} extends the model into a foundation model supporting both understanding and generation across scientific and natural languages, while incorporating nucleic-acid modalities upstream to span genetic information flow.

To achieve bidirectional alignment between both languages while preserving native competence in each, we systematically organize the continued pre-training corpus into four complementary data streams spanning two dimensions: cross-language integration and native single-language modeling. Along the cross-language integration dimension, Section~\ref{sec:sci_to_nl} starts from native scientific corpora to establish scientific reasoning and readable outputs under natural-language conditions, whereas Section~\ref{sec:nl_to_sci} starts from natural-language scientific text and explicitly brings embedded scientific entities and biochemical processes into the unified scientific grammar space. Along the native single-language modeling dimension, Section~\ref{sec:general_data} incorporates general-domain corpora to preserve the base model's general linguistic and reasoning abilities, while Section~\ref{sec:pure_science} continues the LOGOS v1 native sequence pre-training paradigm by independently incorporating pure unimodal scientific corpora to strengthen the model's understanding and modeling of scientific language itself.


Across all streams involving scientific modalities, every record shares the same discrete vocabulary and entity boundary conventions, preserving the LOGOS v1 principles of unified scientific grammar, tokenization of spatial interactions, and form--objective alignment. Figure~\ref{fig:logos15-overview} summarizes the overall composition of these four streams, with detailed sources and scale statistics provided in Appendix~\ref{app:data}. The following subsections introduce the construction of each data stream in turn.

\subsubsection{Scientific-to-Natural Language Interaction}
\label{sec:sci_to_nl}

Building on unified scientific grammar, tokenization of spatial interactions, and form--objective alignment, LOGOS v1 demonstrated the feasibility of cross-domain scientific object generation within a purely sequential autoregressive framework. However, it operates exclusively under predefined grammatical prefixes, leaving it unable to accept natural-language research questions and constraints or produce responses readily readable by human researchers; moreover, nucleic-acid modalities at the upstream end of biological information flow were not yet incorporated into the grammar. To address these limitations, this stream starts from native scientific corpora and couples natural language with scientific grammar within a single sequence through structured science--text pairs. This shifts the model from a pure scientific generative paradigm toward a bilingual foundation model supporting both understanding and generation: translating natural-language queries into precise scientific-grammar conditions on the one hand, and generating scientific objects within the unified scientific grammar space before returning to natural-language expression on the other.

In organizing these corpora, we build upon the multi-domain knowledge spectrum of LOGOS v1 and extend it upstream across genetic information flow. Specifically, we incorporate large-scale cross-species gene and transcript corpora, introducing entity boundary tokens \texttt{<DNAS>}, \texttt{<DNAE>}, \texttt{<RNAS>}, and \texttt{<RNAE>} together with the transcription operator \texttt{<Transcribe>} to construct central-dogma transformation tasks~\citep{crick1970central} spanning gene-to-transcript, transcript-to-protein, and gene-to-protein conversion. Together with the molecular-interaction and chemical-reaction corpora inherited from v1, the native scientific data form a coherent continuum from genetic information transfer through molecular interface recognition to chemical transformation.

To maintain structural consistency across modalities and tasks, every grounded record follows a uniform three-segment format:
\begin{tcolorbox}[
    breakable,
    colframe=mypurple,
    colback=blue!10!white,
    boxrule=0.9pt,
    arc=2mm,
    left=2mm, right=2mm,
    top=1mm, bottom=1mm
]
\begin{enumerate}[leftmargin=*,itemsep=2pt]
    \item \textbf{Natural-language prompt}: specifies the task objective, essential rules, and output format;
    \item \textbf{Scientific-language reasoning}: \texttt{<LOGOS>complete scientific statement</LOGOS>} $\times\, N$, retaining one or more native scientific grammar sequences verbatim for reasoning;
    \item \textbf{Natural-language or structured answer}: introduced by \texttt{Answer:}, building on the scientific-language reasoning to deliver a readable output.
\end{enumerate}
\end{tcolorbox}

This design establishes a complementary division between scientific grammar and natural language: physiological and molecular processes involving scientific modalities can be precisely represented, understood, and reasoned over within the \texttt{<LOGOS>} scientific grammar space, while non-grammatical information such as task intent, output constraints, scalar metrics, and contextual descriptions remains naturally in prose without expanding the vocabulary with ad-hoc tokens. This design preserves the simplicity and unity of the scientific grammar while retaining the expressive flexibility of natural language for diverse research queries.

Crucially, incorporating natural-language interaction preserves all three core modeling principles of LOGOS v1. First, under the unified scientific grammar, inherited and newly added nucleic-acid modalities share a single discrete vocabulary, with entity boundaries in the prompt matching those inside the \texttt{<LOGOS>} statements verbatim so both languages align seamlessly in the same representation space. Second, under tokenization of spatial interactions, interface modeling remains purely sequential without relying on explicit three-dimensional coordinates, using \texttt{<Search>}, \texttt{<Trans>}, and joint complex sequences to encode spatial contacts and chemical equivalence; multi-step processes involving intermediate states---such as pocket localization followed by chemical translation, or eukaryotic transcription followed by protein translation---are represented directly by chaining multiple native \texttt{<LOGOS>} statements in the second segment without inventing composite syntax. Third, under form--objective alignment, continued pre-training optimizes standard autoregressive next-token prediction over the entire sequence, jointly learning natural-language conditioning, scientific-language reasoning, and readable answer generation under a single likelihood objective aligned with post-training and downstream bilingual tasks. See Appendix~\ref{app:data} for concrete examples of the three-segment format.

\subsubsection{Natural-to-Scientific Language Reasoning}
\label{sec:nl_to_sci}

In contrast to Section~\ref{sec:sci_to_nl}, which augments native scientific corpora with natural language, this stream addresses the reverse direction: systematically bringing the scientific structures embedded within natural-language corpora into the unified scientific grammar space. To provide broad multi-scale biological context and open-ended task coverage, such corpora span small molecules, proteins, genomic sequences, cells and pathways, and cross-domain knowledge graphs across two complementary forms: a free-text stream composed of database records, cross-domain mechanistic chains, and tool-computed physicochemical and structural narratives, and an instruction stream aggregating public biological benchmarks alongside protein-binding and genomic feature-localization tasks. However, in these natural-language-centric corpora, molecular and biological sequences typically appear only as passively embedded strings, while structured processes such as binding-site contacts, chemical transformation pathways, and cross-entity recognition remain scattered across prose or detached coordinate lists. Consequently, models struggle to form unified scientific grammar representations, limiting precise understanding and reasoning within the scientific space. To address this, we introduce systematic scientific-language reasoning based on these corpora, preserving their rich multi-scale natural-language context and tool-computed descriptors while explicitly encoding the underlying scientific entities, spatial interfaces, and transformations within the LOGOS scientific grammar to combine broad linguistic coverage with rigorous scientific reasoning.

In constructing this corpus, we organize heterogeneous records progressively from entity alignment to process-level reasoning. At the entity level, across the free-text stream, single-entity instruction tasks, and DNA/RNA functional span-localization tasks, we unify raw entity tags into LOGOS boundary tokens so that scientific entities in natural-language text share the same discrete vocabulary as native scientific data. At the interaction and process level, for multi-entity instruction tasks involving explicit biochemical relationships, we adopt the same three-segment structure as Section~\ref{sec:sci_to_nl}, inserting complete \texttt{<LOGOS>} scientific-language reasoning statements between the natural-language prompt and answer across three core categories. First, for macromolecular spatial interfaces, we project contact residues and masked sites of protein--ligand, protein--protein, and protein--peptide complexes directly into the primary sequence, constructing the three-step representation of \texttt{<Search>}, \texttt{<Trans>}, and ordered interaction sequences, introducing \texttt{<Recover>} and \texttt{<mask>} for masked-site recovery, and using \texttt{<Cyclic>} to explicitly distinguish cyclic peptide topology. Second, for chemical processes and notation alignment, after canonicalizing molecular graphs, we directly reuse \texttt{<React>} and \texttt{<ReverseReact>} to represent forward synthesis, retrosynthesis, and core yield-associated reactions, while extending \texttt{<Trans>} to cross-notation conversions such as SMILES~\citep{weininger1988smiles} to IUPAC nomenclature~\citep{favre2013nomenclature}. Third, for cross-entity prediction tasks including drug--target affinity, drug synergy, immune-peptide recognition, and antibody--antigen binding, scalar values and categorical labels remain in natural language while the underlying biological interactions are explicitly encoded as ordered interaction sequences within \texttt{<LOGOS>} statements.

Across these multi-domain tasks, we follow three concise design principles to balance expressiveness with vocabulary compactness. First, we maximize reuse of the LOGOS v1 grammar, introducing only a small set of core special tokens covering peptides, cyclic topology (\texttt{<Cyclic>}), mask recovery (\texttt{<Recover>}), generic sites (\texttt{<SiteS>} and \texttt{<SiteE>}), nucleic acids, and chemical nomenclature. Second, we use a consistent entity ordering to directly convey the functional roles of interacting partners without introducing redundant relation tokens, while keeping single-entity transformations clearly separated from cross-entity interactions so that interaction semantics remain consistent and unambiguous across tasks. Third, we distinguish modality semantics in site annotation while preserving fine-grained alignment: protein binding pockets remain anchored to \texttt{<PocketS>} and \texttt{<PocketE>}, whereas extended modalities such as peptides adopt \texttt{<SiteS>} and \texttt{<SiteE>}, maintaining single-residue granularity to remain compatible with exact amino-acid-to-SMILES chemical expansion. See Appendix~\ref{app:data} for concrete examples.

\subsubsection{General-Domain Corpora}
\label{sec:general_data}

During continued pre-training, restricting the corpus exclusively to scientific modality sequences and science-specific task data often leads to noticeable degradation in the base model's general language understanding, world knowledge, and complex reasoning abilities~\citep{gu2024cmr,zhang2026adept,harmon2026mapping}. In LOGOS v1, constrained by a compact dense architecture, mixing general natural-language text into training interfered with native scientific generation~\citep{logos2026}. By contrast, in \LOGOSv{}, we systematically incorporate general-domain corpora during continued pre-training to preserve general linguistic and reasoning capabilities while acquiring scientific language.

As shown in Figure~\ref{fig:logos15-overview}, this stream is constructed via proportional sampling from a curated multi-source data pool spanning a broad range of topics. It covers general-domain data including web text, encyclopedic knowledge, mathematics, code, and instruction-based reasoning, while also incorporating academic papers and scientific question-answering corpora in biology, chemistry, and related fields to support both general capability retention and interdisciplinary literature coverage.

\subsubsection{Native Scientific Corpora}
\label{sec:pure_science}

In addition to the corpora described above, we continue the LOGOS v1 paradigm of pre-training directly on native scientific sequences, independently incorporating large-scale pure unimodal scientific corpora during continued pre-training to fundamentally strengthen the model's understanding and modeling of scientific language itself. In its role, this design is analogous to directly incorporating code corpora into general-purpose large language models to strengthen formal language competence~\citep{aryabumi2025code}: by learning thoroughly from raw scientific sequence distributions within the unified discrete space, the model reliably captures evolutionary regularities in proteins and nucleic acids~\citep{rives2021biological,brixi2026genome}, chemical topology in small molecules~\citep{ross2022large}, and compositional rules in materials, complementing the preceding corpora and further improving its representation of multidisciplinary scientific objects.

In terms of composition, this stream retains the single-entity scientific modalities established in LOGOS v1---covering proteins, antibodies, small molecules, binding-site-annotated proteins, and metal--organic frameworks---while further incorporating unimodal DNA and RNA sequences, so that the pure scientific corpus spans multidisciplinary objects from nucleic acids and biomacromolecules to small molecules and crystalline materials. None of these records carry natural-language text; each sequence is encoded purely with its modality-specific entity boundary tokens inside a \texttt{<LOGOS>...</LOGOS>} envelope, sharing the exact discrete vocabulary and boundary conventions of Sections~\ref{sec:sci_to_nl} and~\ref{sec:nl_to_sci}. Refer to Appendix~\ref{app:data} for concrete examples.

\subsection{Exploratory Studies}
\label{sec:studies}
Having constructed the multi-dimensional data framework in Section~\ref{sec:data}, achieving deep integration and capability synergy between scientific and natural languages within a single foundation model still raises a series of fundamental methodological and empirical questions. Through six exploratory studies, this section systematically investigates the underlying principles governing model scaling, cross-language coexistence, scientific representation and reasoning, and self-distillation refinement, providing direct empirical grounding for the key modeling decisions and training strategy of \LOGOSv{} while offering valuable insights and practical references for future work in scientific foundation models.

Specifically, we first verify whether scaling trends under the unified scientific grammar persist across larger scales and newer architectures; building on the resulting capacity headroom, we next examine how scientific and general-domain corpora can coexist in balance. Turning inward to scientific modeling itself, we clarify the essential role of native scientific sequence corpora in representation learning, and turning outward, we test whether multi-domain scientific data organized under the unified scientific grammar transfer positively to scientific tasks expressed in natural language. Moving beyond static representation carriers, we then investigate whether scientific language can serve directly as an explicit reasoning medium to strengthen cross-domain scientific problem solving. Finally, aiming to mitigate the limitations of static manual annotations, we explore scientific self-distillation guided by quantitative domain criteria as a path toward continual self-refinement. The following subsections present the design and findings of each study in turn.

\subsubsection{Scaling Across Model Scales and Architectures}
\label{sec:scaling_study}

LOGOS v1 established a consistent scaling trend at model sizes of 1B, 3B, and 8B parameters under the unified scientific grammar. To examine whether this trend persists at larger model sizes and across newer architectures, we continue pre-training Qwen3.5-9B~\citep{qwen359b2026} and Qwen3.5-35B-A3B~\citep{qwen35modelcard2026} using exactly the same scientific corpus as LOGOS v1, extending the evaluation to 9B and 35B parameters.

As shown in Figure~\ref{fig:scaling_pretraining_loss}, the loss under the same sample budget decreases consistently from 1B to 35B, with clear gaps persisting through convergence. In particular, Qwen3.5-9B converges faster to a lower loss than Qwen3-8B~\citep{yang2025qwen3} at a comparable parameter count, and Qwen3.5-35B-A3B reaches the lowest loss overall, confirming that scaling under the unified scientific grammar holds reliably across larger capacities and newer architectures. In line with these training dynamics, Table~\ref{tab:explore_scale} exhibits a monotonic improvement in overall performance across the tasks. Specifically, Qwen3.5-9B outperforms Qwen3-8B across all four metrics, demonstrating strong cross-generation generalization. Scaling further to Qwen3.5-35B-A3B achieves the best performance on each metric, showing that sparse architectures expand cross-domain scientific capacity while keeping inference cost low.

These results indicate that increasing model parameter capacity under the unified scientific grammar consistently translates into stronger multi-domain scientific modeling while preserving inference efficiency. Beyond providing direct empirical grounding for selecting Qwen3.5-35B-A3B as the primary backbone of \LOGOSv{}, this finding establishes the capacity headroom needed to further explore the coexistence and synergy of scientific and natural languages.

\par\addvspace{.55\baselineskip}\noindent\begin{minipage}{\linewidth}
\centering
\captionsetup{type=figure}
\captionsetup[subfigure]{font={small,rm},labelfont=normalfont,labelformat=parens,labelsep=none,justification=centering,skip=2pt}
\scalebox{.95}{%
\begin{minipage}{\linewidth}
\centering
\begin{subfigure}[t]{.531\linewidth}
  \centering
  \includegraphics[width=\linewidth]{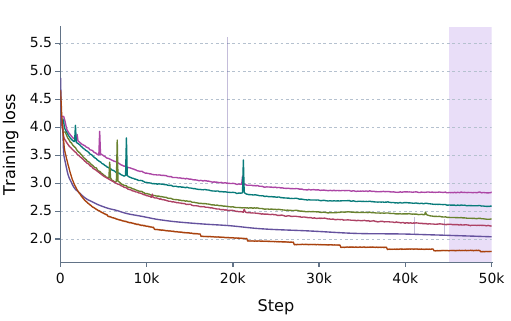}
  \caption{}\label{fig:scaling_loss_full}
\end{subfigure}\hfill
\begin{subfigure}[t]{.459\linewidth}
  \centering
  \includegraphics[width=\linewidth]{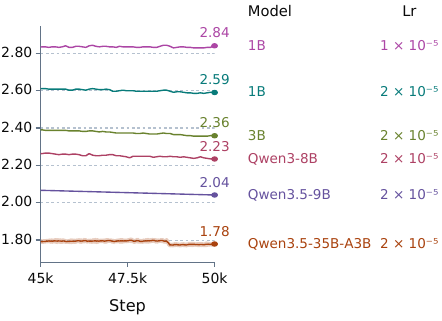}
  \caption{}\label{fig:scaling_loss_zoom}
\end{subfigure}\par
\end{minipage}%
}\par
\captionsetup{skip=3pt,font={stretch=.86}}
\caption{Continued pre-training loss on the original LOGOS v1 corpus. \textbf{a.} Full training trajectories, with curve colors matching those in b. \textbf{b.} Enlarged view of the final 5,000 steps.}
\label{fig:scaling_pretraining_loss}
\end{minipage}\par\vspace{-.3\baselineskip}

\par\addvspace{.55\baselineskip}\noindent\begin{minipage}{\linewidth}
\captionsetup{type=table}
\centering\small
\caption{Scientific task performance of LOGOS v1 across model scales and architectures. H3 and L3 denote amino acid recovery (AAR) rates in the antibody CDR-H3 and CDR-L3 regions, respectively. Avg. rank denotes the mean rank across the four metrics, with lower values indicating better overall performance.}
\label{tab:explore_scale}
\setlength{\tabcolsep}{3pt}
\renewcommand{\arraystretch}{1.12}
\begin{tabular*}{\linewidth}{@{}l@{\extracolsep{\fill}}ccccc@{}}
\toprule
 & \shortstack{Pocket-conditioned\\ligand design} & \multicolumn{2}{c}{\shortstack{Antigen-conditioned\\CDR design}} & \shortstack{MOF\\generation} & \\
\cmidrule(lr){2-2}\cmidrule(lr){3-4}\cmidrule(lr){5-5}
\textbf{LOGOS v1 backbone} & Vina $\downarrow$ & H3 (\%) $\uparrow$ & L3 (\%) $\uparrow$ & VNU (\%) $\uparrow$ & \textbf{Avg. rank} $\downarrow$ \\
\midrule
Llama 3.2-1B~\citep{meta2024llama32} & $-7.64$ & $30.08$ & $62.79$ & 37.96 & 4.50 \\
Llama 3.2-3B~\citep{meta2024llama32} & $-7.73$ & $30.89$ & $61.46$ & 38.97 & 3.75 \\
Qwen3-8B & $-7.76$ & $29.42$ & $62.82$ & 39.02 & 3.50 \\
Qwen3.5-9B & $-7.81$ & $30.76$ & $62.88$ & $39.45$ & 2.25 \\
Qwen3.5-35B-A3B & $\bm{-7.87}$ & $\bm{33.29}$ & $\bm{64.01}$ & $\bm{40.13}$ & \textbf{1.00} \\
\bottomrule
\end{tabular*}
\end{minipage}\par\addvspace{.65\baselineskip}

\subsubsection{Balancing Natural and Scientific Languages}
\label{sec:mixture_study}

Following the observation that larger parameter capacity consistently strengthens multi-domain scientific modeling, we next examine the coexistence and balance of scientific and natural languages. Exploratory experiments in LOGOS v1 showed that directly mixing general natural-language corpora at compact dense scales of 0.6B, 1B, and 3B led to consistent degradation on scientific tasks, primarily due to capacity allocation trade-offs and modality differences under a tight parameter budget. To address this limitation, \LOGOSv{} improves both model capacity and data organization: expanding the backbone to 35B alleviates the parameter bottleneck of compact models, while replacing unstructured mixing of unrelated general text with structured science--text coupling establishes explicit correspondence between the two languages, creating favorable conditions for their coexistence. As an exploratory study, these experiments are conducted under a controlled intermediate training budget rather than the full training schedule, systematically examining corpus mixtures across continued pre-training (CPT) and post-training on scientific language tasks, natural-language scientific tasks, and general language tasks.

As shown in Figure~\ref{fig:mixture_study}(a), with the CPT science-to-general corpus ratio fixed at 3:1, exploring the general-to-science mixture ratio during post-training shows that all three task groups peak at 0.25 (serving as the 3:1 CPT reference). Increasing the CPT science-to-general ratio to 9:1 under the same 0.25 post-training setting yields substantial gains on scientific language tasks and a modest improvement on natural-language scientific tasks, but introduces a 3.73 percentage-point (pp) drop on general language tasks, indicating that a higher scientific proportion in CPT unlocks greater scientific potential while still inducing a trade-off in general capability retention. To mitigate this trade-off, we apply low-learning-rate annealing to the 9:1 CPT model and re-explore the general-to-science mixture ratio in post-training. As shown in Figure~\ref{fig:mixture_study}(b), low-learning-rate annealing shifts the overall trade-off frontier favorably: at the 0.25 post-training ratio, the model achieves further gains on scientific language tasks while narrowing the general-language gap between the 9:1 and 3:1 CPT settings from 3.73~pp to 1.41~pp, attaining a strong balance across task groups.

\par\noindent\begin{minipage}{\linewidth}
\centering
\captionsetup{type=figure}
\newcommand{\mixtureHeading}[1]{{%
  \fontencoding{T1}\fontfamily{DejaVuSans-TLF}\fontseries{m}\fontsize{8.25}{10}\selectfont
  \color[HTML]{242D38}#1}}
\captionsetup[subfigure]{position=top,font={small,rm},labelfont=normalfont,labelformat=parens,labelsep=quad,justification=raggedright,singlelinecheck=false,margin=.02\linewidth,skip=1pt}
\scalebox{.95}{%
\begin{minipage}{\linewidth}
\centering
\includegraphics[trim=26.3bp 0bp 26.3bp 0bp,clip,width=\linewidth]{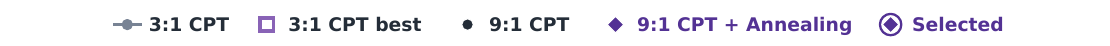}\par\nointerlineskip
\begin{subfigure}[t]{\linewidth}
  \centering
  \caption{\mixtureHeading{Data Mixture Exploration}}\label{fig:mixture_sweep}
  \includegraphics[width=\linewidth]{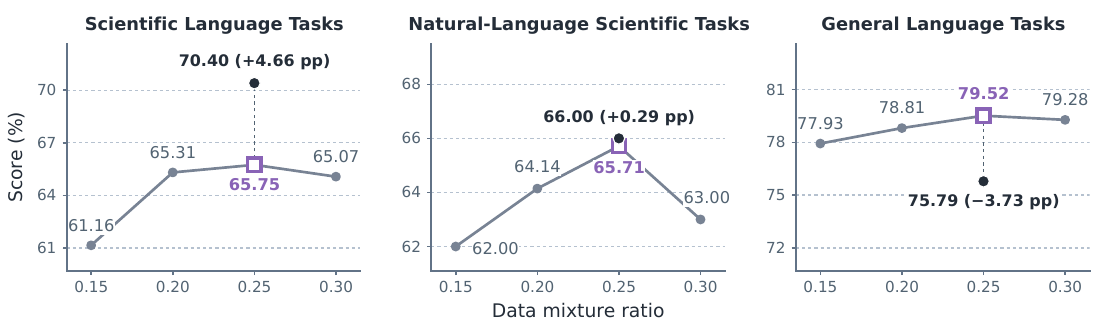}
\end{subfigure}\par
\begin{subfigure}[t]{\linewidth}
  \centering
  \caption{\mixtureHeading{Data Mixture Exploration After Annealing}}\label{fig:mixture_further_cpt}
  \includegraphics[width=\linewidth]{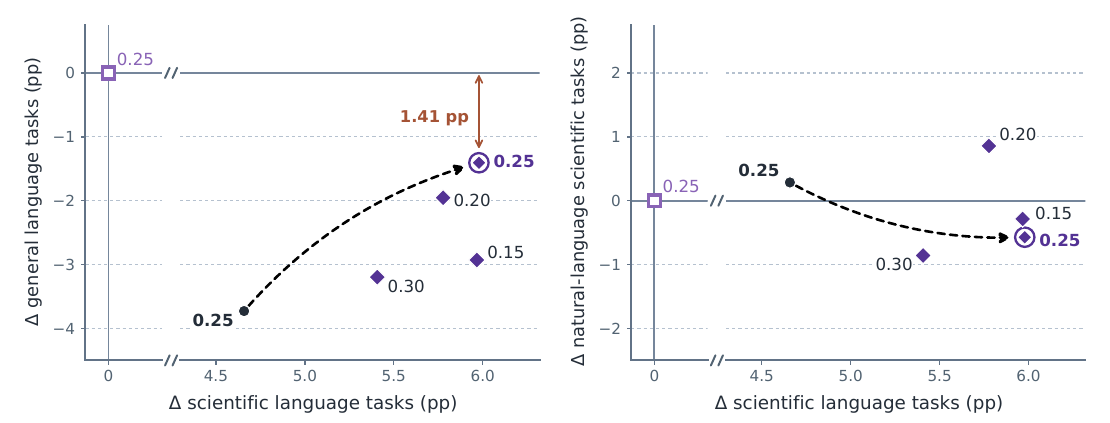}
\end{subfigure}\par
\begin{subfigure}[t]{\linewidth}
  \centering
  \caption{\mixtureHeading{Gains and Losses}}\label{fig:mixture_benchmarks}
  \includegraphics[width=\linewidth]{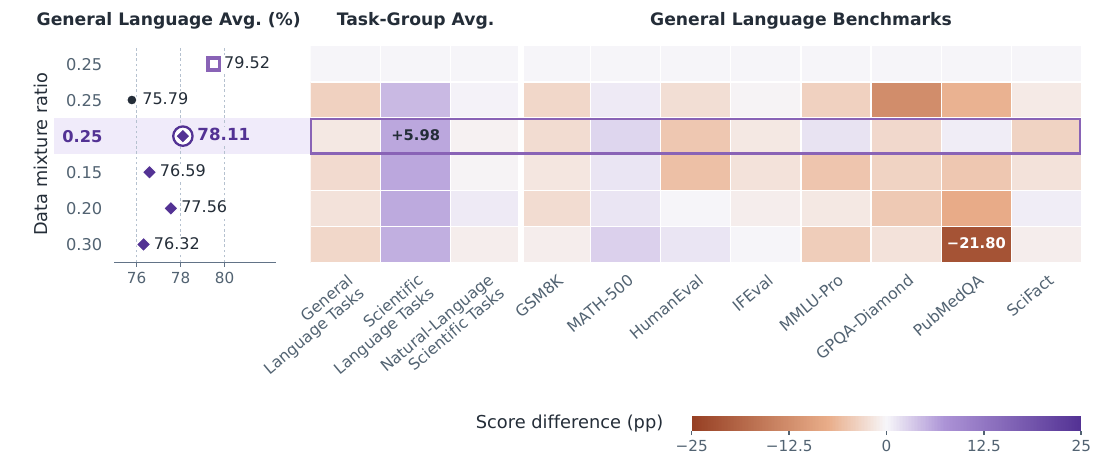}
\end{subfigure}\par
\end{minipage}%
}\par
\captionsetup{skip=1pt}
\caption{Effect of continued pre-training (CPT) and post-training mixtures on scientific and general tasks. \textbf{a.} Under 3:1 science-to-general CPT, all task groups peak at a 0.25 post-training mixture (open squares, reference); 9:1 CPT at 0.25 (black circles) yields marked scientific gains. \textbf{b.} After annealing the 9:1 CPT model, we explore different post-training ratios and report changes in percentage points (pp) relative to the 3:1 CPT reference (upper right indicates stronger performance). At the selected 0.25 (circled diamond), annealing narrows the general-language gap from 3.73 to 1.41~pp while further improving scientific performance. \textbf{c.} Fine-grained comparison of (b) across general benchmarks (purple: gains; orange: losses), confirming the recovery effect of annealing and balanced scientific and general performance under the selected mixture.}
\label{fig:mixture_study}
\end{minipage}\par\addvspace{.65\baselineskip}

\begingroup\setlength{\parskip}{2pt plus 1pt minus 1pt}
The fine-grained benchmark comparison in Figure~\ref{fig:mixture_study}(c) further confirms these trends. Compared with the noticeable drops across multiple general benchmarks under the 9:1 CPT setting without annealing, low-learning-rate annealing substantially restores overall performance across general language benchmarks; meanwhile, relative to other post-training ratios deviating from 0.25, the 0.25 ratio maintains strong scientific performance while avoiding sharp drops on individual general benchmarks. Taken together, supported by larger parameter capacity and structured cross-language coupling, pairing an appropriate corpus mixture with low-learning-rate annealing effectively alleviates the capability trade-off between scientific and general natural languages, enabling native scientific modeling and general language competence to coexist reliably in \LOGOSv{}. Based on these overall results, we determine the final corpus mixture for \LOGOSv{}.\par

\subsubsection{The Role of Native Scientific Corpora}
\label{sec:anchor_study}

Once an overall balance between scientific and general-domain corpora is established, clarifying the role of native scientific sequences in scientific representation learning becomes critical. The information carried by a scientific object extends far beyond textual descriptions of its properties and functions in human literature; more fundamentally, it resides in evolutionary sequence order, molecular topology, and cross-scale structural constraints. For the vast majority of uncharacterized or sparsely documented scientific entities~\citep{durairaj2023uncovering,barrio2023clustering}, natural-language descriptions alone are insufficient to capture their underlying regularities. Beginning with LOGOS v1, we established a paradigm of pre-training directly on large-scale native scientific sequences, unifying proteins, antibodies, small molecules, and materials within a discrete scientific grammar space. While introducing natural-language interaction in \LOGOSv{}, we continue and expand this paradigm through the native scientific corpora in Section~\ref{sec:pure_science}, analogous in function to incorporating code corpora in general-purpose language models to reinforce formal language capability. Notably, recent empirical findings on frontier general-purpose language models show that models such as Claude Opus 5.5 and Claude Fable 5.2 exhibit strong next-residue prediction on sparsely documented protein families, achieving prefix-continuation performance comparable to dedicated protein language models~\citep{tu2026claudeprotein}. This observation suggests that such frontier models have likely incorporated native protein sequence data at scale during training, independently underscoring the importance of learning directly from native scientific sequences.

\par\addvspace{.55\baselineskip}\noindent\begin{minipage}{\linewidth}
\captionsetup{type=figure}
\centering
\includegraphics[width=\linewidth]{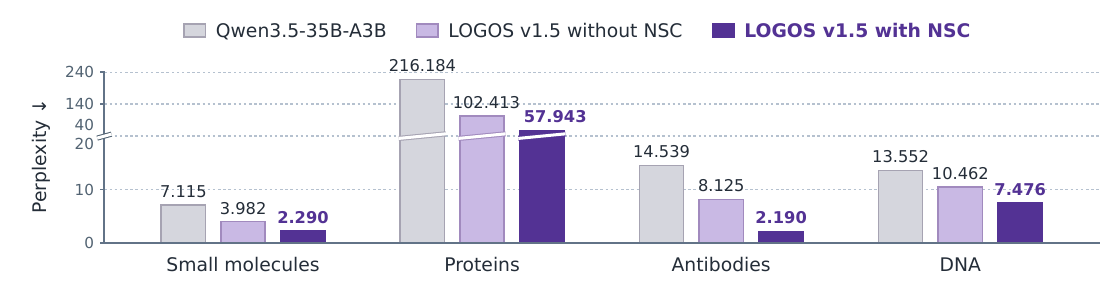}
\caption{Perplexity across scientific modalities. Models are evaluated on the same 5,000 samples within each of four modalities. LOGOS v1.5 trained with native scientific corpora (NSC) achieves substantially lower mean perplexity across all four modalities than both the variant without NSC and the base model.}
\label{fig:nsc_perplexity}
\end{minipage}\par\addvspace{.65\baselineskip}

To examine the practical contribution of native scientific corpora in \LOGOSv{}, we compare training recipes with and without this stream across three evaluation dimensions. First, we evaluate perplexity across scientific modalities to directly measure how native sequence training affects fundamental distribution modeling. Second, following the protein sequence continuation test described above, we measure the first-residue prediction accuracy gap between authentic prefixes and composition-matched shuffled controls on sparsely documented protein families, separating genuine sequence-order modeling from literature recall or compositional bias while placing our models alongside frontier general-purpose LLMs. Finally, on downstream tasks, we compare both recipes after fine-tuning across multiple scientific generation and prediction benchmarks to assess whether stronger native sequence modeling translates into downstream performance gains.

\noindent\begin{minipage}{\linewidth}
\captionsetup{type=figure}
\centering
\includegraphics[width=\linewidth]{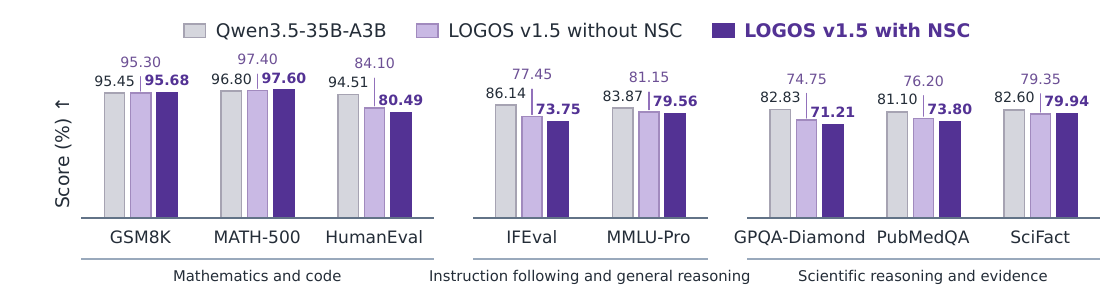}
\caption{Performance on general language tasks. LOGOS v1.5 trained with native scientific corpora (NSC) retains the general language capabilities while substantially improving its understanding of scientific modalities.}
\label{fig:nsc_general_benchmarks}
\end{minipage}\par\addvspace{.65\baselineskip}
\noindent\begin{minipage}{\linewidth}
\captionsetup{type=figure}
\centering
\includegraphics[width=\linewidth]{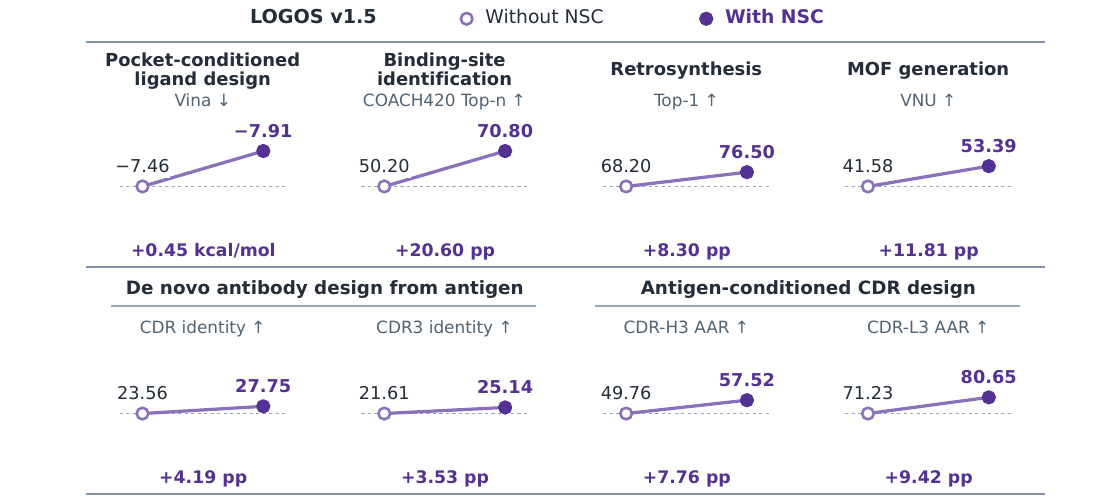}
\caption{Scientific task performance of LOGOS v1.5 trained with and without native scientific corpora (NSC). Incorporating NSC during training yields consistent performance gains across all tasks.}
\label{fig:nsc_tasks}
\end{minipage}\par\addvspace{.65\baselineskip}

As shown in Figure~\ref{fig:nsc_perplexity} and Figure~\ref{fig:nsc_next_amino_acid}, incorporating native scientific corpora substantially reduces perplexity across scientific modalities and yields a noticeably larger accuracy gap between authentic and shuffled sequences on sparsely documented proteins, reflecting stronger modeling of intrinsic sequence order; after fine-tuning, these gains further translate into consistent improvements across downstream scientific tasks which are shown in Figure~\ref{fig:nsc_tasks}. Meanwhile, as shown in Figure~\ref{fig:nsc_general_benchmarks}, performance on general language tasks remains comparable to that of the base model, indicating that these scientific gains are achieved without a substantial decline in general language capabilities. These findings further confirm the soundness and enduring value of pre-training directly on native scientific sequences established since LOGOS v1: native scientific corpora enable the model to internalize structural and evolutionary regularities that natural-language descriptions alone cannot replace, remaining indispensable even as scientific and natural languages are integrated.\par
\endgroup

\noindent\begin{minipage}{\linewidth}
\centering
\captionsetup{type=figure}
\captionsetup[subfigure]{font={small,rm},labelfont=normalfont,labelformat=parens,labelsep=none,justification=centering,skip=2pt}
\scalebox{.95}{%
\begin{minipage}{\linewidth}
\centering
\begin{subfigure}[t]{.565\linewidth}
  \centering
  \includegraphics[width=\linewidth]{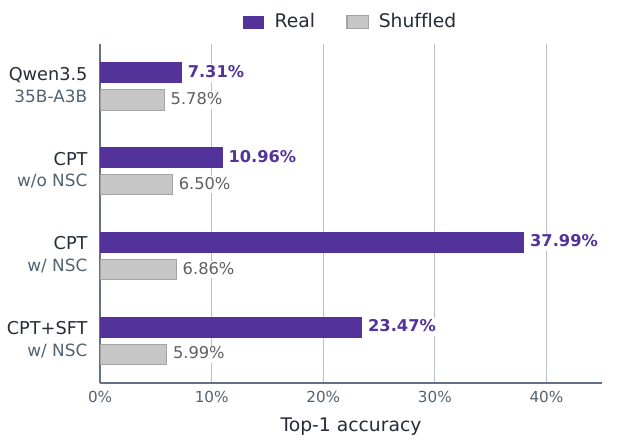}
  \captionsetup{margin={.12\linewidth,0pt},singlelinecheck=false}
  \caption{}\label{fig:nsc_protein_accuracy}
\end{subfigure}\hfill
\begin{subfigure}[t]{.405\linewidth}
  \centering
  \includegraphics[width=\linewidth]{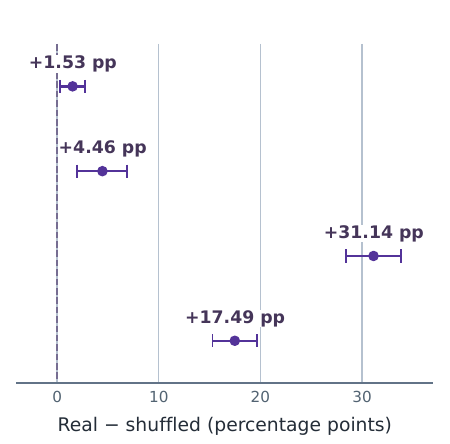}
  \caption{}\label{fig:nsc_protein_difference}
\end{subfigure}\hspace*{.020\linewidth}\par
\end{minipage}%
}\par
\caption{Next-amino-acid prediction under different training settings with native scientific corpora (NSC). We compare top-1 accuracy on 3,340 pairs of real and shuffled protein sequences from 167 Pfam families~\citep{tu2026claudeprotein} across four models: Qwen3.5-35B-A3B, continued pre-training (CPT) without or with NSC, and CPT with NSC followed by post-training. \textbf{a.} Top-1 accuracy on real versus shuffled sequences. \textbf{b.} Real-minus-shuffled accuracy differences in percentage points (pp). Incorporating NSC during CPT markedly widens the accuracy gap, reflecting strong modeling of intrinsic sequence order, while a substantial advantage is retained after post-training.}
\label{fig:nsc_next_amino_acid}
\end{minipage}\par\addvspace{.65\baselineskip}

\subsubsection{Cross-Language Transfer in Scientific Tasks}
\label{sec:transfer_study}

Having established the critical role of native scientific sequences in modeling the intrinsic regularities of scientific objects, we next investigate whether multi-domain scientific data organized under the unified scientific grammar transfer positively to scientific tasks expressed in natural language. Although these tasks involve natural-language interaction, solving them still requires an accurate understanding of molecular transformations, biomacromolecular interactions, and genetic information transfer. To examine this, we retain the natural-language scientific corpora used in Section~\ref{sec:nl_to_sci} in their original form, without introducing \texttt{<LOGOS>} scientific-language reasoning statements, and compare training on these corpora alone with joint training that additionally incorporates the scientific interaction corpora from Section~\ref{sec:sci_to_nl}. Evaluation covers natural-language scientific tasks spanning small molecules, protein binders, and nucleic-acid annotation~\citep{seo2026thebiocollection}. By keeping the original natural-language scientific corpora unchanged, this comparison examines cross-language knowledge transfer from the additional scientific interaction data.

As shown in Table~\ref{tab:explore_transfer}, jointly incorporating scientific interaction data improves overall performance over the baseline trained solely on natural-language scientific corpora. Gains span small-molecule generation and recognition, forward synthesis, protein binder design, and multiple nucleic-acid annotation tasks, with particularly pronounced improvements in Rfam and tRNA annotation. These results support positive transfer from scientific interaction data to natural-language scientific tasks, suggesting that multi-domain data organized under the unified scientific grammar provide complementary knowledge of molecular and biological processes that improves scientific understanding and problem solving through natural-language interaction.

\par\addvspace{.55\baselineskip}\noindent\begin{minipage}{\linewidth}
\captionsetup{type=table}
\centering\small
\caption{Performance on natural-language scientific tasks with and without the scientific interaction data described in Section~\ref{sec:sci_to_nl}. EM denotes exact match. Incorporating these data yields broad improvements in model performance.}
\label{tab:explore_transfer}
\setlength{\tabcolsep}{3pt}
\begin{tabular*}{\linewidth}{@{}l@{\extracolsep{\fill}}lccc@{}}\toprule
\multirow{2}{*}{\textbf{Task}} & \multirow{2}{*}{\textbf{Metric}} & \multicolumn{2}{c}{\textbf{Scientific Interaction Data}} & \multirow{2}{*}{\textbf{Gain($\Delta$)}} \\
\cmidrule(lr){3-4}
 & & \textbf{Without} & \textbf{With} & \\
\midrule
Molecule Description & Morgan Tanimoto $\uparrow$ & 0.1780 & 0.2829 & +0.1049 \\
Molecule Recognition & Both fields EM (\%) $\uparrow$ & 35 & 50 & +15 \\
Forward Synthesis & Canonical EM (\%) $\uparrow$ & 54 & 64 & +10 \\
\addlinespace[2pt]
Binder Design & ipTM $\uparrow$ & 0.2921 & 0.4056 & +0.1135 \\
\addlinespace[2pt]
cCRE & Full JSON EM (\%) $\uparrow$ & 12 & 26 & +14 \\
Open Chromatin & Full JSON EM (\%) $\uparrow$ & 25 & 37 & +12 \\
Splice & Full JSON EM (\%) $\uparrow$ & 100 & 100 & 0 \\
Rfam & Full JSON EM (\%) $\uparrow$ & 65 & 92 & +27 \\
tRNA & Full JSON EM (\%) $\uparrow$ & 45 & 87 & +42 \\
\bottomrule
\end{tabular*}
\end{minipage}\par\addvspace{.65\baselineskip}

\subsubsection{Reasoning in Scientific Language}
\label{sec:reasoning_study}
Having verified the value of scientific language and the unified scientific grammar for representation learning and cross-language knowledge transfer, we next examine whether scientific language can move beyond a static representation carrier to serve as an explicit reasoning medium that directly strengthens scientific problem solving. In general-purpose large language models, intermediate reasoning typically relies on natural-language chains of thought~\citep{wei2022chain}; however, in prose descriptions, structured processes such as molecular topology, spatial binding sites, chemical transformation pathways, and cross-entity interactions are often scattered across verbose text or detached annotations, making it difficult to preserve atom- and residue-level alignment and introducing ambiguity across multi-step derivations. By contrast, the unified scientific grammar expresses these physical and biochemical processes compactly and unambiguously within a discrete scientific language space, capturing entity boundaries, fine-grained spatial correspondences, and functional roles of interacting partners in a uniform form. Performing scientific-language reasoning inside \texttt{<LOGOS>...</LOGOS>} prior to generating the final answer therefore enables the model to map dispersed textual conditions into a precise scientific space, carry out structured inference, and then return naturally to the final response.

To systematically examine the effect of this reasoning mechanism and separate its contributions during training and at test time, we construct three progressive settings while keeping the underlying training data and knowledge sources identical: Setting~A (Baseline) removes \texttt{<LOGOS>...</LOGOS>} scientific-language reasoning statements from the training corpus and generates target answers directly during both training and inference; Setting~B (Training only) incorporates \texttt{<LOGOS>...</LOGOS>} scientific-language reasoning during training while still using direct-answer decoding at test time; and Setting~C (Training + test) uses the same reasoning-trained model as Setting~B, but explicitly generates \texttt{<LOGOS>...</LOGOS>} scientific-language reasoning before producing the final answer at test time. Accordingly, comparing Setting~A to Setting~B ($\Delta$ training) isolates the benefit of reasoning supervision during training under matched direct-answer decoding, whereas comparing Setting~B to Setting~C ($\Delta$ test) isolates the additional gain from explicit test-time reasoning under fixed model parameters. Evaluation covers six representative scientific language tasks, comprehensively assessing the impact of scientific-language reasoning across diverse scientific domains.

As shown in Figure~\ref{fig:reasoning_ablation}, performance improves consistently across all six tasks from Setting~A to Setting~B, with further gains on five of the six tasks under Setting~C, demonstrating the benefits of scientific-language reasoning both during training and at test time. Specifically, even under direct-answer decoding at test time, Setting~B consistently outperforms the baseline Setting~A, indicating that \texttt{<LOGOS>...</LOGOS>} reasoning is not merely a formatting convention, but provides stronger structured supervision during training that helps the model internalize underlying physicochemical regularities and cross-entity dependencies into its representations. On top of this, applying explicit scientific-language reasoning at test time with the same model (Setting~C) brings further gains on most tasks, particularly on tasks involving multi-step transformations, spatial interface recognition, and complex structure generation, confirming the added value of carrying out intermediate inference explicitly within the scientific language space. These overall improvements across training and test stages, spanning diverse scientific language tasks, show that scientific-language reasoning is not a heuristic specific to a single modality or task, but a general modeling and reasoning mechanism for science. More broadly, this finding highlights a deeper role for scientific language in foundation models: beyond providing a unified symbolic system for representing scientific objects, it can directly serve as a native reasoning medium, advancing foundation models from representing and generating scientific objects under a unified grammar toward genuinely reasoning within the scientific language space.

\par\addvspace{.55\baselineskip}\noindent\begin{minipage}{\linewidth}
\captionsetup{type=figure}
\centering
\includegraphics[width=\linewidth]{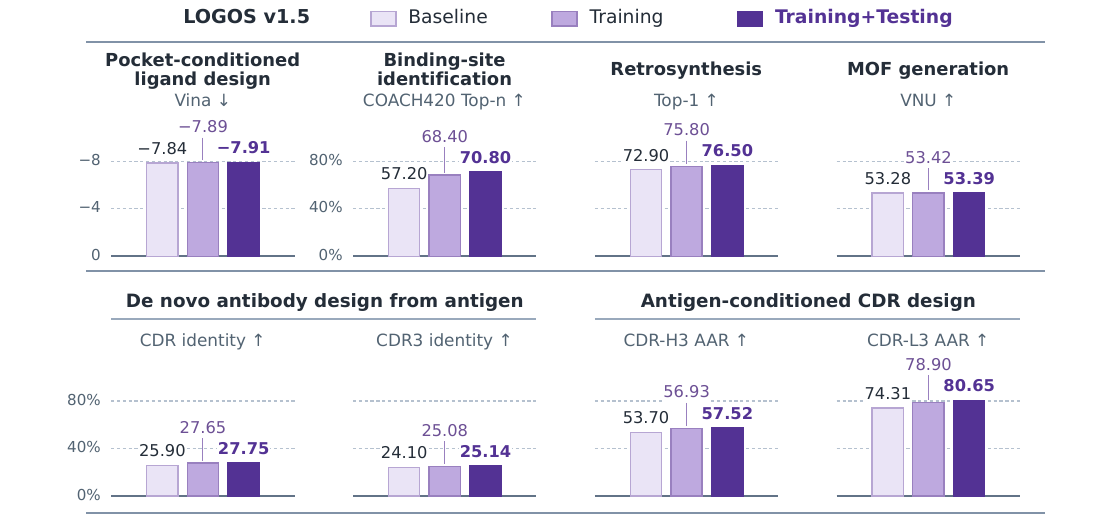}
\caption{Scientific-language reasoning during training and at test time in LOGOS v1.5. Baseline omits scientific-language reasoning in both stages; Training includes it only during training with direct-answer decoding; and Training+Testing applies it in both stages. Training improves performance across all six tasks relative to Baseline, while Training+Testing yields further gains on five of the six tasks. Both settings outperform Baseline across all eight metrics.}
\label{fig:reasoning_ablation}
\end{minipage}\par\addvspace{.65\baselineskip}

\subsubsection{Scientific Self-Distillation}
\label{sec:self_distill_study}
After fully leveraging static corpora through model scaling, corpus organization, and scientific-language reasoning, another major challenge facing scientific foundation models is the scarcity of high-quality experimentally annotated data. Across many scientific tasks, the quality of candidate outputs can be assessed through quantitative physical, geometric, or computational chemistry metrics. Leveraging this property, we introduce scientific self-distillation (SSD) during post-training: using the smaller pure-science model LOGOS v1-8B as the teacher, we sample diverse candidate objects for target scientific tasks, filter high-quality samples according to domain-relevant quantitative criteria, and incorporate them into the post-training data of \LOGOSv{}, expanding high-quality supervision beyond static manual annotations.

To systematically evaluate the effect of scientific self-distillation, we perform task-specific candidate sampling and filtering across four scientific language tasks inherited from LOGOS v1---pocket-conditioned ligand design, protein binding-site identification, retrosynthesis prediction, and unconditional material generation---and compare the downstream performance of \LOGOSv{} before and after incorporating distilled data. Specifically, for pocket-conditioned ligand design, we sample candidate ligands for target pockets and select high-affinity molecules using lower Vina docking scores together with computational chemistry filters; for protein binding-site identification, we run inference on annotated protein pocket data and select high-accuracy samples based on the distance between predicted binding sites and ground-truth ligands; for retrosynthesis prediction, we sample multiple precursor candidates for target molecules and select high-quality samples through chemical validity checks and reaction precedent support; and for unconditional material generation, we sample candidate metal--organic frameworks at scale and prioritize structurally valid candidates with high novel building block (NBB) quality.

As shown in Figure~\ref{fig:scientific_self_distillation}, incorporating scientific self-distillation data yields consistent gains for \LOGOSv{} across all four scientific language tasks. Notably, although \LOGOSv{} initially trails the same-scale pure-science LOGOS v1 35B-A3B model on native scientific tasks before distillation as it simultaneously supports general language and cross-language interaction, distilling from the smaller LOGOS v1-8B teacher enables \LOGOSv{} not only to surpass the 8B teacher across all tasks, but also to exceed the pure-science LOGOS v1 35B-A3B model on three of these tasks. These results demonstrate that using a smaller pure-science model as the teacher can turn high-quality candidates into effective post-training supervision, pushing the scientific capabilities of \LOGOSv{} to a new level while preserving its general language competence, and offering a viable path for scientific foundation models to mitigate the limitations of static annotations and achieve continual self-refinement.

\par\addvspace{.55\baselineskip}\noindent\begin{minipage}{\linewidth}
\captionsetup{type=figure}
\centering
\includegraphics[width=.95\linewidth]{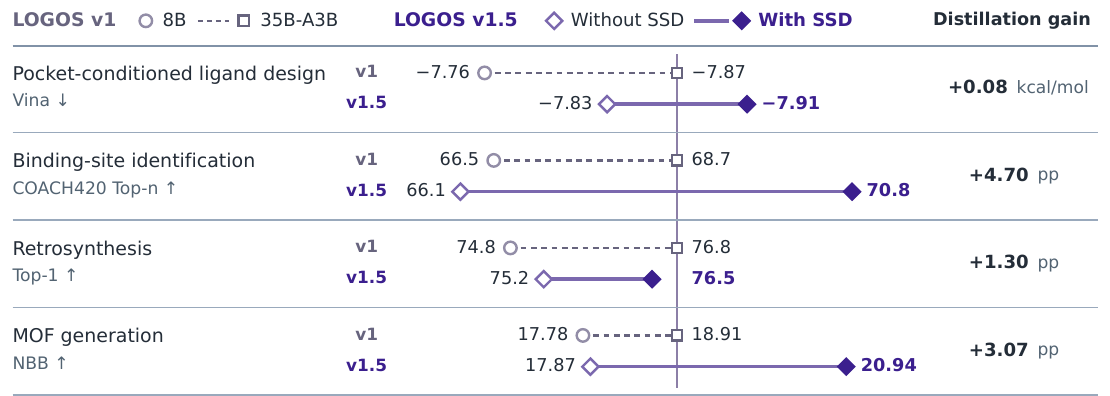}
\caption{Scientific self-distillation (SSD) on four scientific language tasks. Using LOGOS v1-8B as the teacher, SSD yields consistent gains across all four tasks, enabling \LOGOSv{} to surpass the 8B teacher and even exceed the pure-science LOGOS v1 35B-A3B model on three of these tasks. This demonstrates that distilling from the smaller LOGOS v1-8B teacher pushes the scientific capabilities of \LOGOSv{} to a new level while preserving its general language competence.}
\label{fig:scientific_self_distillation}
\end{minipage}\par\addvspace{.65\baselineskip}

\subsection{Model and Training}
\label{sec:model_training}

\subsubsection{Model Architecture}
\label{sec:architecture}

Our framework continues to adopt the autoregressive language model as its unified modeling architecture. For the main experiments, we select Qwen3.5-35B-A3B~\citep{qwen35modelcard2026} as the primary backbone of \LOGOSv{} to support joint modeling of scientific and natural languages across multidisciplinary tasks.

For vocabulary construction, the model retains the complete vocabulary of the base language model and extends it with the scientific grammar special tokens defined in Section~\ref{sec:data}, encompassing the modality boundaries and interaction operators inherited from LOGOS v1 together with newly introduced tokens for nucleic acids, peptides, and generic sites, allowing natural language and multimodal scientific objects to coexist within a single discrete vocabulary. For parameter initialization, both the model backbone and existing embedding layer inherit pre-trained weights from the base language model, while only the embedding parameters corresponding to the newly added scientific grammar tokens are randomly initialized. As validated by the exploratory studies in LOGOS v1, this initialization strategy effectively transfers the general sequence-modeling priors and inductive biases of pre-trained language models, preserving natural-language competence while providing a strong starting point for multi-domain scientific modeling.

\subsubsection{Training Pipeline}
\label{sec:training}

As illustrated in Figure~\ref{fig:logos15-overview}, the training pipeline of \LOGOSv{} comprises two sequential stages---continued pre-training and post-training---corresponding respectively to the unified acquisition of cross-language scientific knowledge and the joint activation of multi-domain interaction, reasoning, and generation capabilities. Detailed training configurations are provided in Appendix~\ref{app:detailed-configurations}.

\textbf{Continued Pre-training.} In the continued pre-training stage, we train autoregressively on the four corpus streams constructed in Section~\ref{sec:data} using the mixture calibrated in Section~\ref{sec:studies}, optimizing standard next-token prediction to maximize the log-likelihood of training sequences. Following the findings in Section~\ref{sec:mixture_study}, we conclude continued pre-training with a learning-rate annealing phase and use the resulting checkpoint to initialize post-training. Through joint modeling within the shared discrete vocabulary, the model simultaneously acquires intrinsic regularities of scientific sequences, bidirectional alignment between scientific and natural languages, and stable general linguistic and reasoning capabilities.

\textbf{Post-training.} In the post-training stage, we perform joint training across three capability groups---native scientific generation and transformation, natural-language scientific question answering and prediction, and general instruction following and reasoning---to co-activate multi-domain downstream capabilities under one unified interface. All training examples follow a consistent instruction--output format strictly aligned with the scientific grammar used during continued pre-training; whenever an example involves \texttt{<LOGOS>...</LOGOS>} scientific-language reasoning, both the reasoning statements and the final answer are placed on the output side while the task query and constraints reside on the input side, preventing information leakage while guiding the model to reason within the scientific language space prior to delivering its final answer. In addition, we employ the scientific self-distillation method validated in Section~\ref{sec:self_distill_study} for post-training data construction, filtering high-quality candidates with domain-relevant quantitative criteria across representative scientific tasks to enrich post-training supervision beyond static annotations. Training jointly across these tasks and curated examples activates both natural-language scientific interaction and native scientific generation while preserving general conversational and reasoning competence.

%% file: LOGOS/Evaluation.tex
\section{Evaluation}

\label{sec:evaluation}
To comprehensively evaluate \LOGOSv{} after integrating scientific and natural languages, this section conducts systematic benchmarks across three complementary capability dimensions, complemented by representative case studies and analysis. Different from LOGOS v1~\citep{logos2026}, which focused solely on native scientific benchmarks, our evaluation framework examines not only continued advances on specialized scientific modeling and generation, but also natural-language scientific interaction and general-language performance, characterizing how scientific expertise and general intelligence coexist within a single foundation model.

Specifically, Section~\ref{sec:scientific_eval} evaluates native scientific modeling and generation across six representative domain tasks; Section~\ref{sec:science_nl_eval} assesses understanding and problem solving on multi-scale natural-language scientific tasks; Section~\ref{sec:general_eval} compares \LOGOSv{} against its base model and other scientific foundation models on standardized general benchmarks to measure retention of general linguistic and reasoning capabilities; finally, Section~\ref{sec:cases} illustrates the model's behavior in concrete scientific scenarios through case studies and analysis. Evaluation configurations are detailed in Appendix~\ref{app:evaluation}.

\subsection{Scientific Language Tasks}
\label{sec:scientific_eval}
This subsection systematically evaluates \LOGOSv{} on native scientific modeling and generation across six representative domain tasks: pocket-conditioned ligand design, protein ligand-binding site identification, retrosynthesis prediction, unconditional material generation, de novo antibody design from antigen, and antigen-conditioned CDR design. The results are summarized in Table~\ref{tab:scientific-language-results}, comparing \LOGOSv{} against domain-specific specialist models, the LOGOS v1 series, and general-purpose large language model baselines under a unified evaluation setting.

\begin{table}[H]
\centering
\captionsetup{justification=raggedright,singlelinecheck=false,labelfont=bf,skip=5pt}
\caption{Performance on scientific language tasks. Gray text indicates that the scientific grammar space of LOGOS v1 does not cover the task settings. A dash (–) indicates that no valid output was generated.}
\label{tab:scientific-language-results}
\definecolor{SLaccent}{HTML}{203A82}
\definecolor{SLband}{HTML}{E9EEFF}
\definecolor{SLwash}{HTML}{EFEBF5}
\definecolor{SLrule}{HTML}{CFD8EE}
\newcommand{\SLhead}[1]{{\fontsize{6.4}{7.2}\selectfont\sffamily\shortstack{#1}}}
\newcommand{\SLgrid}[3][.0725]{\begin{tabular}{@{}
  >{\raggedright\arraybackslash}m{.092\linewidth}
  >{\raggedright\arraybackslash}m{.140\linewidth}
  *{#2}{>{\centering\arraybackslash}m{#3\linewidth}}
  >{\centering\arraybackslash}m{#1\linewidth}
  >{\centering\arraybackslash}m{.0675\linewidth}
  *{3}{>{\centering\arraybackslash}m{.048\linewidth}}
  >{\columncolor{SLwash}[0pt][0pt]\centering\arraybackslash}m{.053\linewidth}@{}}}
\setlength{\tabcolsep}{0pt}
\fontsize{7.7}{9.3}\selectfont
\renewcommand{\arraystretch}{1.06}
\SLgrid[.0875]{1}{.416}
\arrayrulecolor{SLaccent}\toprule[.8pt]
\textbf{Task} & \textbf{Metric} & \textbf{Domain-specific models} &
\textbf{Qwen3.5} & \textbf{\resizebox{\linewidth}{.92\height}{DeepSeek-}\newline V4.1-} & \multicolumn{3}{c}{\textbf{LOGOS v1}} &
\cellcolor[HTML]{49376C}\SLhead{\color{white}\bfseries LOGOS}\\
& & & \mbox{35B-A3B} & Flash & 1B & 3B & 8B & \cellcolor[HTML]{49376C}\textbf{\textcolor{white}{v1.5}}\\
\arrayrulecolor{SLrule}\midrule\end{tabular}\par
\SLgrid{9}{0.047889}
\rowcolor{SLband}[0pt][0pt] \multicolumn{2}{l}{\hspace{2pt}\textcolor{SLaccent}{\sffamily\bfseries\shortstack[l]{Pocket-conditioned\\ligand design}}} & \SLhead{3D\\SBDD} & \SLhead{Graph\\BP} & \SLhead{DiffBP} & \SLhead{D3FG} & \SLhead{Decomp\\Diff} & \SLhead{Pocket\\2Mol} & \SLhead{Target\\Diff} & \SLhead{Tam\\Gen} & \SLhead{Nature\\LM\\8$\times$7B} &  &  &  &  &  & \\[1pt]
 & Vina $\downarrow$ & $-6.32$ & $-4.61$ & $-7.28$ & $-6.70$ & $-7.13$ & $-6.95$ & $-7.38$ & $-6.79$ & $-6.91$ &$-5.99$ & $-7.43$ & $-7.64$ & $-7.73$ & $-7.76$ & $\mathbf{-7.91}$\\
 & QED $\uparrow$ & 0.49 & 0.44 & 0.45 & 0.49 & 0.50 & 0.50 & 0.53 & 0.55 & 0.53 & 0.55 & 0.52 & 0.55 & 0.55 & 0.57 & \textbf{0.58}\\
 & SAS $\uparrow$ & 0.62 & 0.60 & 0.59 & 0.61 & 0.63 & 0.69 & 0.65 & 0.70 & 0.72 & 0.73 & 0.73 & 0.73 & \textbf{0.74} & 0.73 & 0.73\\
 & LogP & 0.51 & 3.22 & 5.01 & 1.49 & 1.25 & 2.39 & 1.63 & 2.55 & 0.96 & 0.43 & 1.59 & 1.28 & 1.41 & 1.22 & 1.12\\
 & LPSK $\uparrow$ & 4.70 & 4.73 & 4.51 & 4.72 & 4.41 & 4.55 & 4.57 & 4.68 & 4.70 & 4.80 & 4.28 & 4.69 & 4.71 & 4.71 & \textbf{4.82}\\
\end{tabular}\par
\vspace{3pt}
\SLgrid{5}{0.086200}
\rowcolor{SLband}[0pt][0pt] \multicolumn{2}{l}{\hspace{2pt}\textcolor{SLaccent}{\sffamily\bfseries\shortstack[l]{Binding-site\\identification}}} & \SLhead{Fpocket} & \SLhead{SiteHound} & \SLhead{MetaPocket\\2.0} & \SLhead{DeepSite} & \SLhead{P2Rank\textsuperscript{*}} &  &  &  &  &  & \\[1pt]
COACH420 & Top-$n$ (\%) $\uparrow$ & 56.4 & 53.0 & 63.4 & 56.4 & \textbf{72.0} & - & 18.3 & 59.2 & 65.0 & 66.5 & 70.8\\
 & Top-$(n+2)$ (\%) $\uparrow$ & 68.9 & 69.3 & 74.6 & 63.4 & \textbf{78.3} & - & 20.1 & 66.5 & 70.6 & 74.8 & 77.0\\
\arrayrulecolor{SLrule}\hline
HOLO4K & Top-$n$ (\%) $\uparrow$ & 52.4 & 50.1 & 57.9 & 45.6 & \textbf{68.6} & - & 16.9 & 58.0 & 58.2 & 58.5 & 63.1\\
 & Top-$(n+2)$ (\%) $\uparrow$ & 63.1 & 62.1 & 68.6 & 48.2 & 74.0 & - & 18.2 & 67.7 & 68.0 & 68.9 & \textbf{74.1}\\
\end{tabular}\par
\vspace{3pt}
\SLgrid{6}{0.071833}
\rowcolor{SLband}[0pt][0pt] \multicolumn{2}{l}{\hspace{2pt}\textcolor{SLaccent}{\sffamily\bfseries\shortstack[l]{Retrosynthesis}}} & \SLhead{LocalRetro} & \SLhead{R-SMILES} & \SLhead{EditRetro} & \SLhead{NatureLM\\(1B)} & \SLhead{NatureLM\\(8B)} & \SLhead{NatureLM\\(8$\times$7B)} &  &  &  &  &  & \\[1pt]
 & Top-1 (\%) $\uparrow$ & 51.5 & 56.0 & 60.8 & 68.6 & 70.2 & 71.9 & 7.13 & 16.35 & 64.0 & 71.5 & 74.8 & \textbf{76.5}\\
 & Top-3 (\%) $\uparrow$ & 76.5 & 79.1 & 80.6 & 86.8 & 85.9 & \textbf{87.4} & 15.02 & 20.14 & 72.4 & 74.2 & 75.6 & 78.4\\
\end{tabular}\par
\vspace{3pt}
\SLgrid{2}{0.215500}
\rowcolor{SLband}[0pt][0pt] \multicolumn{2}{l}{\hspace{2pt}\textcolor{SLaccent}{\sffamily\bfseries\shortstack[l]{MOF generation}}} & \SLhead{MOFDiff} & \SLhead{MOFFlow-2} &  &  &  &  &  & \\[1pt]
 & Valid (\%) $\uparrow$ & 10.13 & 38.84 & - & 3.41 & 44.46 & 45.14 & 45.19 & \textbf{63.42}\\
 & VNU (\%) $\uparrow$ & 7.95 & 31.35 & - & 1.57 & 37.96 & 38.97 & 39.02 & \textbf{53.39}\\
 & NBB (\%) $\uparrow$ & 0.00 & 10.10 & - & 0.74 & 16.77 & 17.23 & 17.78 & \textbf{20.94}\\
\end{tabular}\par
\vspace{3pt}
\SLgrid{4}{.10775}
\rowcolor{SLband}[0pt][0pt]\multicolumn{2}{l}{\hspace{2pt}\textcolor{SLaccent}{\sffamily\bfseries\shortstack[l]{De novo antibody\\design from antigen}}} & \SLhead{ProtT5} & \SLhead{ProGen2} & \SLhead{ProGen3} & \SLhead{ProtGPT3} & & & & & & \\[1pt]
 & \mbox{\phantom{CDR}\llap{Framework} identity $\uparrow$} & $59.84$ & $58.99$ & $55.39$ & $57.59$ & 10.92& 54.37 & \textcolor{gray}{$33.11$} & \textcolor{gray}{$33.23$} & \textcolor{gray}{$33.28$} & $\mathbf{62.46}$\\[2pt]
 & CDR identity $\uparrow$ & $24.15$ & $25.22$ & $22.62$ & $23.55$ &4.73 & 23.28 & \textcolor{gray}{$13.28$} & \textcolor{gray}{$12.83$} & \textcolor{gray}{$13.64$} & $\mathbf{27.75}$\\[2pt]
 & CDR3 identity $\uparrow$ & $21.86$ & $22.42$ & $19.7$ & $20.8$ & 3.99 & 18.41 & \textcolor{gray}{$12.00$} & \textcolor{gray}{$11.04$} & \textcolor{gray}{$11.81$} & $\mathbf{25.14}$\\[2pt]
\rowcolor{SLband}[0pt][0pt]\multicolumn{2}{l}{\hspace{2pt}\textcolor{SLaccent}{\sffamily\bfseries\shortstack[l]{Antigen-conditioned\\CDR design}}} & \SLhead{ProtT5} & \SLhead{ProGen2} & \SLhead{ProGen3} & \SLhead{ProtGPT3} & & & & & & \\[1pt]
 & H1 $\uparrow$ & 70.33 & 69.86 & 66.31 & 66.28 & - & 30.18 & \textcolor{gray}{58.82} & \textcolor{gray}{60.19} & \textcolor{gray}{60.33} & \textbf{76.16}\\
 & H2 $\uparrow$ & 61.22 & 59.55 & 51.34 & 53.91 & - & 20.71 & \textcolor{gray}{52.57} & \textcolor{gray}{51.26} & \textcolor{gray}{53.89} & \textbf{76.08}\\
 & H3 $\uparrow$ & 43.71 & 41.17 & 37.22 & 37.65 & - & 15.91 & \textcolor{gray}{30.08} & \textcolor{gray}{30.89} & \textcolor{gray}{29.42} & \textbf{57.52}\\
 & L1 $\uparrow$ & 76.70 & 74.99 & 67.79 & 71.42 & - & 31.01 & \textcolor{gray}{70.38} & \textcolor{gray}{73.46} & \textcolor{gray}{76.12} & \textbf{82.08}\\
 & L2 $\uparrow$ & 77.28 & 76.36 & 68.63 & 68.16 & - & 26.86 & \textcolor{gray}{74.86} & \textcolor{gray}{75.75} & \textcolor{gray}{76.49} & \textbf{82.67}\\
 & L3 $\uparrow$ & 67.41 & 64.26 & 57.60 & 58.98 & - & 26.48 & \textcolor{gray}{62.79} & \textcolor{gray}{61.46} & \textcolor{gray}{62.82} & \textbf{80.65}\\
\arrayrulecolor{SLaccent}\bottomrule[.8pt]\end{tabular}\par\smallskip
{\footnotesize\raggedright \textsuperscript{*}P2Rank requires 3D protein structures as input. Operating purely on sequences without 3D input, \LOGOSv{} achieves comparable performance and even surpasses P2Rank on HOLO4K Top-$(n+2)$.\par}
\end{table}

\textbf{Pocket-conditioned ligand design.} This task aims to generate high-affinity small-molecule ligands de novo conditioned on the local chemical environment of a target protein binding pocket. On the PDBBind dataset~\citep{wang2005pdbbind}, we evaluate binding affinity via Vina docking score alongside multi-dimensional medicinal chemistry metrics including QED, synthetic accessibility SAS, lipophilicity LogP, and Lipinski's Rule of Five LPSK, comparing \LOGOSv{} against 3D structure-based specialist generative models, the LOGOS v1 series, and general-purpose large language model baselines.

As shown in Table~\ref{tab:scientific-language-results}, without relying on explicit three-dimensional atomic coordinates, \LOGOSv{} surpasses domain-specific specialist models, the LOGOS v1 series, and general-purpose large language model baselines across both binding affinity and medicinal chemistry metrics. In LOGOS v1, directly mixing general natural-language corpora degraded ligand generation due to capacity competition; in \LOGOSv{}, the model achieves stronger joint optimization across the classic trade-off between binding strength and drug-likeness. These results indicate that, supported by greater parameter capacity, structured cross-language coupling, a balanced corpus mixture, and retained native scientific sequence training, incorporating natural-language interaction does not impair highly structure-sensitive drug design capabilities, and the multi-scale biomedical and structure--activity knowledge embedded in natural language may further offer positive support for ligand generation.

\textbf{Protein Ligand-Binding Site Identification.} This task requires accurately locating putative small-molecule binding pockets on a protein, serving as an essential prerequisite for virtual screening and lead discovery. Following the standard pocket-center distance criterion on the COACH420~\citep{yang2013protein} and HOLO4K~\citep{schmidtke2010large} benchmarks, we report Top-$n$ and Top-$(n+2)$ success rates, comparing \LOGOSv{} operating solely on one-dimensional amino acid sequences against structure-based specialist methods requiring three-dimensional protein structures, the LOGOS v1 series, and general-purpose large language model baselines.

As reported in Table~\ref{tab:scientific-language-results}, \LOGOSv{} significantly outperforms the LOGOS v1 series and general-purpose large language model baselines on both Top-$n$ and Top-$(n+2)$ across COACH420 and HOLO4K, further narrowing the gap with three-dimensional structure-based specialist predictors and surpassing most structure-dependent baselines from one-dimensional amino acid sequences alone. Whereas general-purpose large language models struggle to extract implicit spatial contact patterns directly from long amino acid sequences, \LOGOSv{} leverages binding-site localization and complex interaction modeling within the unified scientific grammar to achieve accurate spatial pocket identification from sequence alone, substantially broadening applicability to proteins without experimentally resolved three-dimensional structures.

\textbf{Retrosynthesis Prediction.} Aimed at chemical synthesis route planning, this task infers plausible reactant precursors given a target product molecule. On the USPTO-50K benchmark~\citep{lowe2012extraction,schneider2016s}, we evaluate Top-1 and Top-3 prediction accuracy, comparing \LOGOSv{} against specialist retrosynthesis models, the LOGOS v1 series, and general-purpose large language model baselines.

As shown in Table~\ref{tab:scientific-language-results}, \LOGOSv{} leads specialist retrosynthesis methods, the LOGOS v1 series, and general-purpose large language model baselines in Top-1 accuracy. By leveraging explicit scientific-language reasoning alongside broader cross-domain chemical semantics, \LOGOSv{} captures molecular transformation regularities more effectively prior to predicting precursors, further consolidating top-ranked route precision while improving multi-candidate pathway coverage.

\textbf{Unconditional Material Generation.} This task evaluates the ability to generate chemically valid and structurally novel metal--organic frameworks de novo without component constraints. Following the MOFFlow-2 evaluation protocol~\citep{kim2026flexible}, we assess generation quality across three progressively stricter criteria---chemical validity Valid, valid-novel-unique rate VNU, and novel building block rate NBB---comparing \LOGOSv{} against specialist models, the LOGOS v1 series, and general-purpose large language model baselines.

As shown in Table~\ref{tab:scientific-language-results}, \LOGOSv{} surpasses specialist material generation models, the LOGOS v1 series, and general-purpose large language model baselines across Valid, VNU, and NBB. Unlike conditional tasks, unconditional material generation supplies no compositional or sequential cues on the input side, directly testing the fidelity and exploratory capacity of the model's native generative distribution; maintaining distributional stability and diversity in such unconditional generation poses a heightened challenge when integrating large-scale natural language and multi-task interaction. Through independently retained native scientific sequence pre-training combined with scientific self-distillation targeting novel building blocks, \LOGOSv{} stabilizes its underlying molecular and material priors and reliably expands beyond known metal--linker combinations, delivering concurrent gains in structural validity and building-block innovation.

\textbf{De Novo Antibody Design from Antigen.} This task requires generating a complete antibody sequence de novo conditioned on a target antigen sequence. Evaluation measures amino acid sequence identity against the reference antibody separately across framework regions, overall complementarity-determining regions CDRs, and the hypervariable CDR3 loop, comparing \LOGOSv{} against specialist protein language models, the LOGOS v1 series, and general-purpose large language model baselines.

As shown in Table~\ref{tab:scientific-language-results}, \LOGOSv{} outperforms specialist protein language models, the LOGOS v1 series, and general-purpose large language model baselines across framework regions, overall CDRs, and the most challenging hypervariable CDR3 loop. Generating full-length antibodies de novo requires simultaneously satisfying two distinct biological constraints over long sequences: framework regions must maintain highly conserved structural integrity, whereas CDRs---particularly CDR3---must exhibit antigen-specific sequence variation. Relative to general-purpose large language models and unimodal protein baselines, \LOGOSv{} unifies antibody sequence priors with antigen--antibody cross-entity interaction modeling in a single representation space, balancing framework conservation with antigen-targeting specificity across full-length generation.

\textbf{Antigen-Conditioned CDR Design.} Focusing on the fine-grained design of the antigen--antibody binding interface, this task requires generating the six complementarity-determining region loops---heavy-chain H1 through H3 and light-chain L1 through L3---conditioned on the target antigen and antibody framework context. We report amino acid recovery separately for each loop, comparing \LOGOSv{} against specialist protein language models, the LOGOS v1 series, and general-purpose large language model baselines.

As shown in Table~\ref{tab:scientific-language-results}, \LOGOSv{} substantially outperforms specialist protein language models, the LOGOS v1 series, and general-purpose large language model baselines across all six heavy- and light-chain loops, with particularly pronounced advantages on the highly variable heavy-chain H3 loop that governs antigen-binding specificity. This result further demonstrates that combining large-scale native antibody scientific sequence pre-training---which thoroughly captures the sequence distributions of hypervariable loops---with antigen--antibody cross-entity interaction modeling in the unified scientific grammar enables the model to balance local sequence plausibility with cross-molecular recognition constraints in highly variable binding-interface design.

\subsection{Natural-Language Scientific Tasks}
\label{sec:science_nl_eval}
Following the evaluation of native scientific tasks, this subsection assesses the capability of \LOGOSv{} to understand scientific instructions and handle multimodal scientific objects through natural-language interaction. Using TheBioCollection benchmark suite~\citep{seo2026thebiocollection}, we evaluate nine representative tasks across three categories---small molecules, protein binders, and nucleic-acid annotation---as summarized in Table~\ref{tab:biocollection-results}, comparing \LOGOSv{} against multiple general-purpose large language model baselines.

\begin{table}[H]
\centering
\captionsetup{justification=raggedright,singlelinecheck=false,labelfont=bf,skip=5pt}
\caption{Performance on natural-language scientific tasks. EM denotes exact match.}
\label{tab:biocollection-results}
\definecolor{BCaccent}{HTML}{203A82}
\definecolor{BCband}{HTML}{E9EEFF}
\definecolor{BCwash}{HTML}{EFEBF5}
\definecolor{BCrule}{HTML}{CFD8EE}
\fontsize{8.5}{10.2}\selectfont
\setlength{\tabcolsep}{0pt}
\renewcommand{\arraystretch}{1.04}
\begin{tabular}{@{}>{\raggedright\arraybackslash}p{.196\linewidth}>{\raggedright\arraybackslash}p{.244\linewidth}*{5}{>{\centering\arraybackslash}m{.092\linewidth}}>{\columncolor{BCwash}[0pt][0pt]\centering\arraybackslash}m{.100\linewidth}@{}}
\arrayrulecolor{BCaccent}\toprule
\textbf{Task} & \textbf{Metric} & \shortstack{Qwen3.5\\35B-A3B} & \shortstack{Qwen3.8\\27B} & \shortstack{Qwen3.8-\\Max} & {\fontsize{7.8}{8.6}\selectfont\shortstack{DeepSeek-\\V4.1-\\Flash}} & \shortstack{TheBio\\Collection} & \cellcolor[HTML]{49376C}\color{white}\bfseries\shortstack{LOGOS\\v1.5}\\
\arrayrulecolor{BCrule}\midrule
\rowcolor{BCband}\multicolumn{8}{l}{\hspace{3pt}\strut\fontsize{8}{10.2}\sffamily\bfseries\textcolor{BCaccent}{Small molecules}}\\
Molecule Description & Validity (\%) $\uparrow$ & 42 & 64 & 88 & 91 & 89 & \textbf{99}\\
 & SMILES Levenshtein $\downarrow$ & 49.452 & 53.80 & \textbf{47.705} & 50.209 & 99.700 & 50.303\\
 & MACCS Tanimoto $\uparrow$ & 0.5209 & 0.4780 & 0.5367 & 0.5693 & 0.4540 & \textbf{0.5699}\\
 & Morgan Tanimoto $\uparrow$ & 0.2545 & 0.1980 & 0.2606 & \textbf{0.2893} & 0.1490 & 0.2829\\
\hline
Molecule Recognition & First field EM (\%) $\uparrow$ & 57 & 60 & 68 & 72 & 50 & \textbf{78}\\
 & Second field EM (\%) $\uparrow$ & 37 & 44 & 37 & 37 & 38 & \textbf{58}\\
 & Both fields EM (\%) $\uparrow$ & 28 & 33 & 28 & 30 & 29 & \textbf{50}\\
\hline
Forward Synthesis & Validity (\%) $\uparrow$ & 76 & 77 & 83 & 85 & \textbf{100} & \textbf{100}\\
 & Canonical EM (\%) $\uparrow$ & 2 & 2 & 27 & 28 & 14 & \textbf{64}\\
 & SMILES Levenshtein $\downarrow$ & 24.289 & 22.06 & 13.785 & 11.435 & 16.200 & \textbf{4.780}\\
 & MACCS Tanimoto $\uparrow$ & 0.5705 & 0.6356 & 0.7867 & 0.8097 & 0.7560 & \textbf{0.9048}\\
 & Morgan Tanimoto $\uparrow$ & 0.3980 & 0.4685 & 0.6564 & 0.6857 & 0.5780 & \textbf{0.8421}\\
\rowcolor{BCband}\multicolumn{8}{l}{\hspace{3pt}\strut\fontsize{8}{10.2}\sffamily\bfseries\textcolor{BCaccent}{Protein binders}}\\
Binder Design & Nondegeneracy (\%) $\uparrow$ & 92 & 96 & \textbf{100} & 91 & \textbf{100} & \textbf{100}\\
 & Complex pLDDT $\uparrow$ & 62.9660 & 61.7565 & 63.6188 & 64.9207 & 64.6000 & \textbf{79.9226}\\
 & ipTM  $\uparrow$ & 0.2040 & 0.2010 & 0.2553 & 0.2235 & 0.2890 & \textbf{0.4056}\\
\rowcolor{BCband}\multicolumn{8}{l}{\hspace{3pt}\strut\fontsize{8}{10.2}\sffamily\bfseries\textcolor{BCaccent}{DNA and RNA annotation}}\\
cCRE & Full JSON EM (\%) $\uparrow$ & 1 & 0 & 1 & 0 & 1 & \textbf{26}\\
 & Coordinate EM (\%) $\uparrow$ & 3 & 4 & 8 & 2 & 42 & \textbf{91}\\
 & Categorical EM (\%) $\uparrow$ & 29 & 35 & \textbf{47} & 31 & 29 & 30\\
 & Subsequence EM (\%) $\uparrow$ & 1 & 0 & 3 & 0 & 17 & \textbf{86}\\
\hline
Open Chromatin & Full JSON EM (\%) $\uparrow$ & 0 & 1 & 3 & 0 & 8 & \textbf{37}\\
 & Coordinate EM (\%) $\uparrow$ & 3 & 4 & 7 & 0 & 22 & \textbf{37}\\
 & Categorical EM (\%) $\uparrow$ & 41 & 35 & 46 & 46 & \textbf{85} & 83\\
 & Subsequence EM (\%) $\uparrow$ & 2 & 2 & 5 & 0 & 15 & \textbf{84}\\
\hline
Splice& Full JSON EM (\%) $\uparrow$ & 10 & 14 & 25 & 14 & \textbf{100} & \textbf{100}\\
 & Coordinate EM (\%) $\uparrow$ & 51 & 70 & 91 & 48 & \textbf{100} & \textbf{100}\\
 & Categorical EM (\%) $\uparrow$ & 28 & 20 & 28 & 28 & \textbf{100} & \textbf{100}\\
 & Subsequence EM (\%) $\uparrow$ & 25 & 19 & 27 & 28 & \textbf{100} & \textbf{100}\\
\hline
Rfam & Full JSON EM (\%) $\uparrow$ & 5 & 18 & 21 & 7 & 37 & \textbf{92}\\
 & Coordinate EM (\%) $\uparrow$ & 41 & 80 & 37 & 69 & 84 & \textbf{94}\\
 & Categorical EM (\%) $\uparrow$ & 82 & 86 & 87 & 87 & 84 & \textbf{96}\\
 & Subsequence EM (\%) $\uparrow$ & 9 & 18 & 27 & 8 & 38 & \textbf{92}\\
\hline
tRNA & Full JSON EM (\%) $\uparrow$ & 2 & 1 & 4 & 1 & 10 & \textbf{87}\\
 & Coordinate EM (\%) $\uparrow$ & 21 & 18 & 28 & 41 & 40 & \textbf{89}\\
 & Categorical EM (\%) $\uparrow$ & 2 & 1 & 6 & 4 & 12 & \textbf{95}\\
 & Subsequence EM (\%) $\uparrow$ & 3 & 1 & 6 & 6 & 12 & \textbf{95}\\
\arrayrulecolor{BCaccent}\bottomrule
\end{tabular}\par\vspace{3pt}
\end{table}

\textbf{Small-Molecule Understanding and Transformation.} This group spans Molecule Description, Molecule Recognition, and Forward Synthesis, testing bidirectional conversion between natural-language descriptions and molecular chemical structures. As shown in Table~\ref{tab:biocollection-results}, \LOGOSv{} ranks first or ties for first on 10 of the 12 metrics across these three tasks. Crucially, these benchmarks distinguish surface syntactic validity from substantive chemical accuracy. Under complex chemical instructions, general-purpose large language models often fail to consistently produce valid SMILES strings, and even when outputting valid structures they frequently err on exact product matching and multi-attribute recognition. By contrast, \LOGOSv{} combines high structural validity with marked gains in joint multi-field exact match on Molecule Recognition and in exact product recovery and molecular fingerprint similarity on Forward Synthesis. In particular, its canonical exact match rate on Forward Synthesis reaches 64\%, more than twice that of the strongest baseline (28\%). These results demonstrate how the unified scientific grammar and scientific-language reasoning support deeper chemical semantic understanding.

\textbf{Protein Binder Generation.} This task requires generating candidate protein binder sequences conditioned on target information and design constraints specified in natural language, evaluated across non-degeneracy, complex structural confidence pLDDT, and interface confidence ipTM. As reported in Table~\ref{tab:biocollection-results}, \LOGOSv{} scores 100\% on non-degeneracy, tying two other models. For predicted complexes, it ranks first in mean pLDDT (79.9226) and mean ipTM (0.4056).

\textbf{DNA and RNA Functional Annotation.} This group covers five nucleic-acid sequence analysis tasks---cis-regulatory elements cCRE, Open Chromatin, Splice, Rfam non-coding RNA families, and tRNA Anticodon---evaluated across four progressively stricter metrics spanning coordinate localization, categorical assignment, subsequence extraction, and full structured record match. As shown in Table~\ref{tab:biocollection-results}, simultaneously achieving exact span localization, functional classification, and strict structured formatting over long nucleic-acid sequences remains challenging for general-purpose large language models, often yielding low full-record exact match rates. By contrast, \LOGOSv{} ranks first or ties for first in 18 of the 20 task--metric combinations across these five tasks, confirming the effectiveness of incorporating nucleic-acid modalities and unified entity boundaries into the scientific grammar. Taken together across all nine tasks spanning three domains, \LOGOSv{} opens a clear margin over general-purpose large language model baselines, showing that unified scientific representation and scientific-language reasoning translate effectively into accurate problem solving under open natural-language instructions.

\subsection{General Language Tasks}
\label{sec:general_eval}
Following LOGOS v1, existing scientific foundation models vary widely in targeted scientific modalities, symbolic representations, and task interfaces, each excelling in distinct niches and making strictly equivalent head-to-head comparison difficult on any single domain benchmark. By contrast, general language understanding, logical reasoning, and scientific text verification provide a standardized, publicly reproducible common yardstick on which scientific foundation models across different paradigms can be directly compared alongside general-purpose base models. At the same time, evaluating whether \LOGOSv{} preserves the general competence of its base model after large-scale scientific continued pre-training and post-training is essential for assessing the success of joint scientific--natural language modeling.

To this end, Table~\ref{tab:general-retention} evaluates eight representative benchmarks across three core capability groups: GSM8K, MATH-500, and HumanEval for mathematical reasoning and code generation; IFEval and MMLU-Pro for instruction following and broad multi-subject knowledge; and GPQA-Diamond, PubMedQA, and SciFact for graduate-level scientific reasoning and scientific literature verification. Under unified evaluation settings, we compare \LOGOSv{} against the Qwen3.5 series across multiple parameter scales, including its base model Qwen3.5-35B-A3B, as well as other representative scientific foundation models.

As shown in Table~\ref{tab:general-retention}, \LOGOSv{} achieves an average score of 81.50 across these general benchmarks, highlighting two noteworthy observations. First, relative to the Qwen3.5 series, \LOGOSv{} exceeds models up to the 4B scale on average and approaches its base model Qwen3.5-35B-A3B, while achieving slight improvements on mathematical reasoning (GSM8K and MATH-500). At the same time, given that pre-trained foundation models undergo extensive optimization with proprietary data and compute, fully recovering all of their general capabilities under limited resources remains challenging; \LOGOSv{} still exhibits modest declines on several general benchmarks, trailing its base model by 6.41 percentage points on average, yet keeps its target linguistic and reasoning abilities within a competitive range. Second, under the same standardized benchmarks, \LOGOSv{} demonstrates a clear advantage in general-language retention over representative scientific foundation models. More broadly, these results suggest that intensive scientific domain adaptation need not entail severe erosion of general linguistic and reasoning competence; under constrained data and compute budgets, balanced multi-stream corpus mixtures and structured cross-language training enable models to develop strong specialized scientific capabilities while retaining a considerable degree of general-purpose competence, offering a practical empirical reference for the co-evolution of general intelligence and specialized scientific modeling.

\begin{table}[H]
\centering
\captionsetup{justification=raggedright,singlelinecheck=false,labelfont=bf,skip=5pt}
\newcommand{\GLbelow}[2][0pt]{\makebox[26pt][c]{%
  \makebox[0pt]{\color{GLaccent!8}\rule[-3.6pt]{\linewidth}{12pt}}%
  \makebox[0pt]{\color{GLaccent!80}\rule[-3.6pt]{\linewidth}{#1}}%
  \makebox[0pt]{#2}}}
\caption{Performance on general language tasks. $\Delta$ denotes the average score difference relative to \LOGOSv{}. * denotes a value taken directly from the original source for that model.}
\label{tab:general-retention}
\definecolor{GLaccent}{HTML}{203A82}
\definecolor{GLband}{HTML}{E9EEFF}
\definecolor{GLwash}{HTML}{EFEBF5}
\newcommand{\GLgroup}[2]{\multicolumn{#1}{c}{\fontsize{8}{10}\sffamily\bfseries\color{GLaccent}\shortstack{#2}}}
\newcommand{\GLbench}[1]{{\fontsize{7.4}{8.1}\sffamily\bfseries\shortstack{#1}}}
\newcommand{\GLdelta}[1]{\makebox[26pt][c]{$#1$}}
\fontsize{8.5}{10}\selectfont
\setlength{\tabcolsep}{0pt}
\renewcommand{\arraystretch}{1.2}
\begin{tabular}{@{}>{\raggedright\arraybackslash}m{.166\linewidth}*{3}{>{\centering\arraybackslash}m{.089\linewidth}}*{2}{>{\centering\arraybackslash}m{.094\linewidth}}*{2}{>{\centering\arraybackslash}m{.09\linewidth}}>{\centering\arraybackslash}m{.075\linewidth}>{\centering\arraybackslash}m{.059\linewidth}>{\centering\arraybackslash}m{.065\linewidth}@{}}
\arrayrulecolor{GLaccent}\toprule
\rowcolor{GLband} & \GLgroup{3}{Mathematics and code} & \GLgroup{2}{Instruction following\\and general reasoning} & \GLgroup{3}{Scientific reasoning\\and evidence} & & \\
\cmidrule(lr){2-4}\cmidrule(lr){5-6}\cmidrule(lr){7-9}
\textbf{Model} & \GLbench{GSM8K} & \GLbench{MATH-500} & \GLbench{HumanEval} & \GLbench{IFEval} & \GLbench{MMLU-Pro} & \GLbench{GPQA-\\Diamond} & \GLbench{PubMedQA} & \GLbench{SciFact} & \GLbench{Avg.} & \GLbench{\boldmath$\Delta$}\\[2pt]
\midrule
\multicolumn{11}{@{}l@{}}{\cellcolor{GLband}\hspace{3pt}\fontsize{8}{10}\sffamily\bfseries\textcolor{GLaccent}{Foundation models}}\\
Qwen3.5-0.8B & 10.39 & 1.00 & 23.78 & 54.34 & 6.51 & 0.51 & 57.60 & 41.89 & 24.50 & \GLbelow{\GLdelta{-57.00}}\\
Qwen3.5-2B & 58.30 & 41.20 & 46.95 & 69.87 & 52.20 & 38.38 & 76.20 & 66.67 & 56.22 & \GLbelow{\GLdelta{-25.28}}\\
Qwen3.5-4B & 92.72 & 77.00 & 77.44 & 81.52 & 76.60 & 74.75 & 77.70 & 80.53 & 79.78 & \GLbelow[.65pt]{\GLdelta{-1.72}}\\
Qwen3.5-9B & 95.00 & 84.80 & 84.15 & 82.26 & 81.24 & 79.29 & 80.70 & 82.30 & 83.72 & \GLdelta{+2.22}\\
Qwen3.5-35B-A3B & 95.45 & 96.80 & \textbf{94.51} & \textbf{86.14} & \textbf{83.87} & \textbf{82.83} & \textbf{81.10} & \textbf{82.60} & \textbf{87.91} & \GLdelta{+6.41}\\
\addlinespace[2pt]
\multicolumn{11}{@{}l@{}}{\cellcolor{GLband}\hspace{3pt}\fontsize{8}{10}\sffamily\bfseries\textcolor{GLaccent}{Scientific foundation models}}\\
BioMatrix & 40.56 & 49.40 & 15.85 & 22.37 & 24.82 & 19.70 & 26.80 & 43.07 & 30.32 & \GLdelta{-51.18}\\
TheBioCollection & 48.98 & 1.00 & 11.59 & 12.75 & 9.93 & 15.66 & 41.80 & 5.60 & 18.41 & \GLdelta{-63.09}\\
Coatl-1 & 19.60\textsuperscript{*} & 19.00\textsuperscript{*} & 1.22 & 60.10\textsuperscript{*} & 20.30\textsuperscript{*} & 19.19 & 55.00 & 40.71 & 29.39 & \GLdelta{-52.11}\\
\rowcolor{GLwash}\textcolor[HTML]{49376C}{\bfseries LOGOS v1.5} & \textbf{95.68} & \textbf{97.60} & 80.49 & 73.75 & 79.56 & 71.21 & 73.80 & 79.94 & \textbf{81.50} & {\color{black}\bfseries\boldmath\GLdelta{0.00}}\\
\bottomrule
\end{tabular}
\par\smallskip
\vspace{3pt}\parbox[t]{\linewidth}{\fontsize{9.2}{11.5}\selectfont Given that the foundation models results from extensive optimization with proprietary data and compute, fully recovering their general capabilities remains a substantial challenge. Nevertheless, under limited resources, our approach recovers target general capabilities within a competitive range, incurring an average reduction of approximately 6 percentage points while endowing the model with strong specialized scientific capabilities.}\par\vspace{-7.5pt}
\end{table}

\subsection{How Does LOGOS Process Scientific Information?}
\label{sec:cases}

A generated sequence can appear plausible in isolation yet fail to satisfy a constraint in the prompt. In \LOGOSv{}, a single task may require the model to combine constraints expressed in natural language with those encoded in scientific sequences. Benchmark scores alone offer little insight into how the model processes these constraints or whether its internal representations reflect the scientific principles underlying the task. Tracing attention during generation can reveal which parts of the prompt receive the most weight~\citep{vig2021bertology} and whether the resulting patterns correspond to known features of molecular recognition. Comparing attribution scores across prediction targets can help identify shared and target-specific patterns of parameter sensitivity.

Using an interpretability tool developed by our team, we conduct a preliminary analysis of \LOGOSv{} at two complementary levels. Within antigen-conditioned antibody design, we examine whether attention during CDR-H3 prediction reflects the spatial organization of the antibody--antigen interface and the experimentally measured effects of antigen substitutions on binding affinity. Across five prediction targets, we use gradient-based attribution to score groups of model parameters (nodes). We ask whether high-attribution nodes cluster in the same decoder layers and how much the selected node sets overlap across targets.

\subsubsection{A Case Study of Attention during Scientific Sequence Generation}
\label{sec:cdr-attention}

Antibody--antigen recognition depends on the spatial and chemical complementarity between the interacting molecular surfaces. Residues that are widely separated along the antigen sequence can become spatially adjacent upon folding, forming a discontinuous epitope recognized by the antibody~\citep{amit1986three}. The complementary arrangement of surface geometries and chemical groups enables favorable interactions, including hydrogen bonding and hydrophobic interactions~\citep{davies1996interactions,li2003snapshots}. This raises an intriguing question: \textbf{Can a model operating on scientific sequences alone exhibit attention patterns consistent with the three-dimensional organization of molecular recognition?}

\begin{figure}[H]
  \centering
  \includegraphics[width=.97\linewidth]{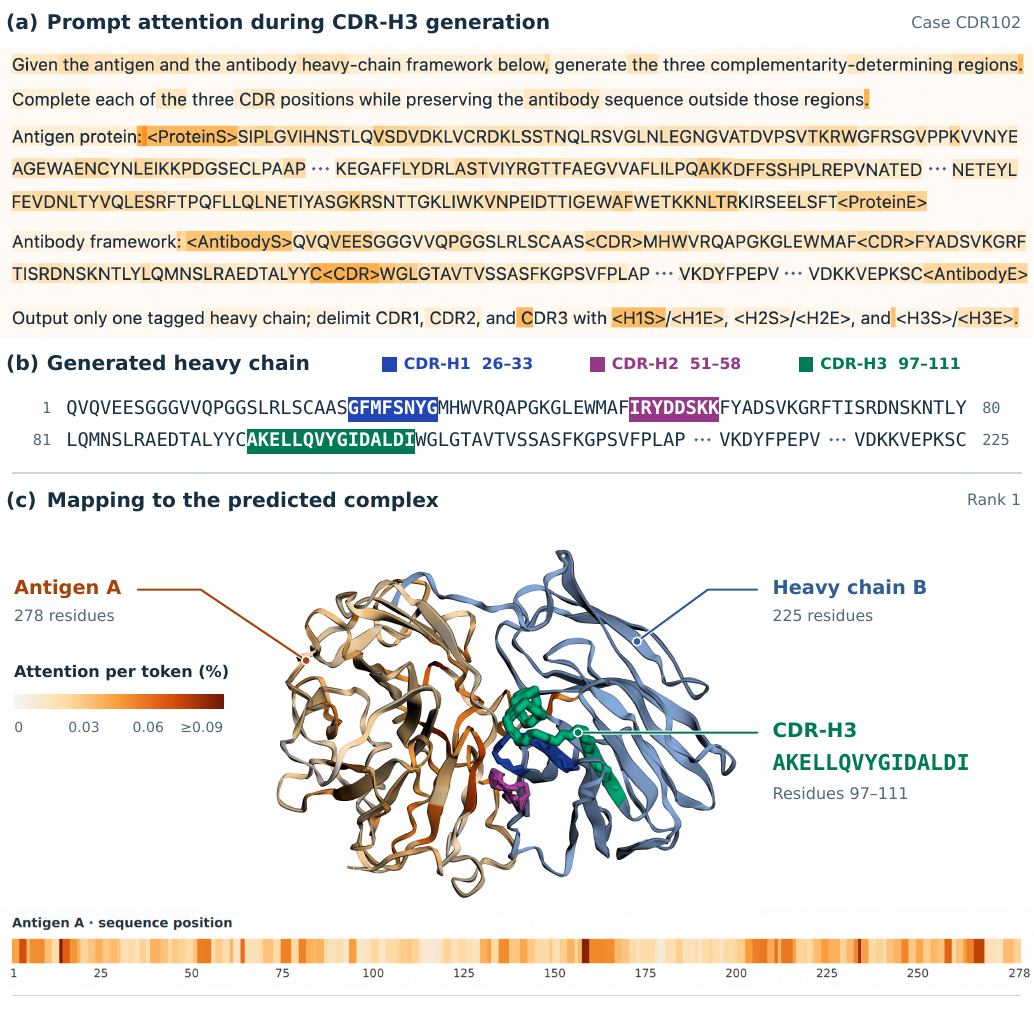}
  \caption{\textbf{Attention during CDR-H3 generation in case CDR102.}
  \textbf{(a)} Prompt attention averaged over eight prediction steps, 16 heads per layer, and ten full-attention layers.
  \textbf{(b)} The generated heavy chain, with CDR-H3 in green.
  \textbf{(c)} The same scores mapped onto the antigen sequence and the top-ranked predicted complex. Residues encoded by one token share its score. See Appendix~\ref{app:cdr102-attention} for details.}
  \label{fig:cdr102-attention}
\end{figure}

To explore this question, we examine CDR102, a randomly sampled example from the antigen-conditioned CDR design task. The prompt pairs an antigen sequence with an antibody heavy-chain framework in which all three missing regions are represented by the same \texttt{<CDR>} marker. During CDR-H3 generation, the third marker receives more attention on average than either of the first two (Figure~\ref{fig:cdr102-attention}(a)), indicating a position-specific attention preference for the region being generated (Figure~\ref{fig:cdr102-attention}(b)).

{\clubpenalty=10000
\textbf{A more striking pattern emerges in the distribution of attention across the antigen sequence.} Several antigen positions receiving relatively high attention are widely dispersed along the primary sequence. When we map the same attention scores onto the predicted structure of the complex, some of these positions come into spatial proximity to the generated CDR-H3 loop (Figure~\ref{fig:cdr102-attention}(c)). This correspondence is particularly interesting because \LOGOSv{} receives no explicit three-dimensional coordinates during generation.\par}

The observed attention pattern is consistent with a fundamental feature of antibody--antigen recognition, whereby residues distant in sequence contribute collectively to a spatially localized binding interface. This observation suggests that native scientific sequence modeling may capture aspects of the spatial organization underlying molecular recognition. Whether the model also captures the chemical complementarity of the interacting surfaces, and whether these attention patterns causally influence generation, remain open questions.

\begin{figure}[H]
  \centering
  \includegraphics[width=\linewidth]{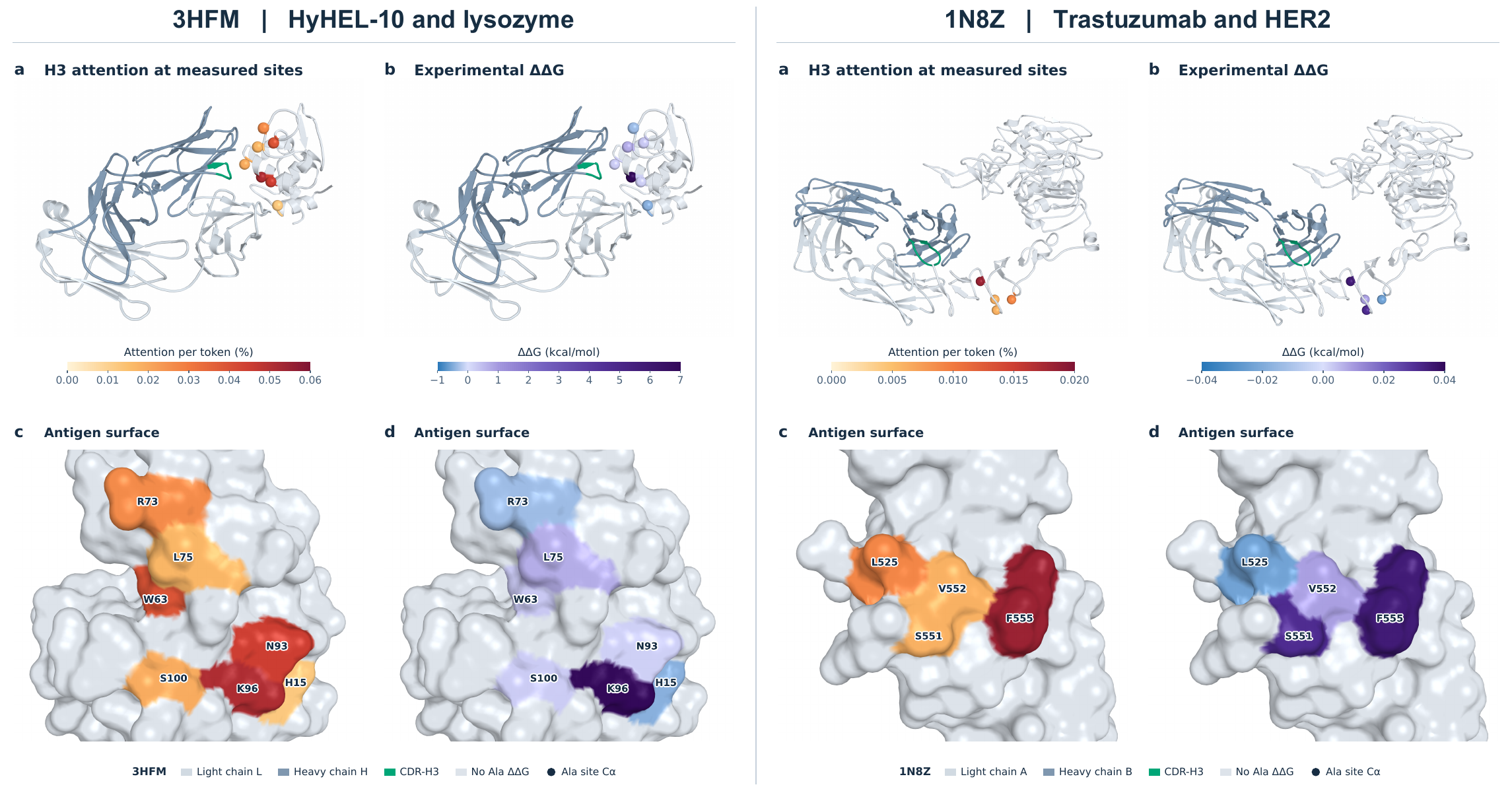}
  \caption{\textbf{Attention during CDR-H3 prediction and experimental binding energetics in 3HFM (left) and 1N8Z (right).} For each complex, \textbf{(a)} and \textbf{(b)} show prompt attention and experimental $\Delta\Delta G$, respectively, at the measured antigen sites. CDR-H3 is shown in green. \textbf{(c)} and \textbf{(d)} map the same quantities onto the antigen surface. Gray denotes sites without alanine-substitution measurements. Color scales differ between complexes.}
  \label{fig:attention-binding-energetics}
\end{figure}

\subsubsection{Attention and Experimental Binding Energetics}
\label{sec:attention-binding-energetics}

The spatial correspondence observed above raises a further question. \textbf{Beyond the spatial organization of the binding interface, does the attention of \LOGOSv{} also reflect the energetic contributions of individual antigen residues to antibody binding?}

To investigate this question, we randomly selected two antibody–antigen complexes with experimentally determined structures, HyHEL-10 bound to hen egg-white lysozyme (PDB: 3HFM) and trastuzumab bound to human HER2 (PDB: 1N8Z). We obtain experimental measurements of changes in binding free energy ($\Delta\Delta G$) upon single-residue alanine substitution from the mutational dataset compiled by \citet{islam2024antigenmutations}. Positive $\Delta\Delta G$ values indicate weakened binding upon substitution. Following the attention extraction procedure described in Appendix~\ref{app:cdr102-attention}, we measure the attention allocated to each antigen token while predicting the experimentally determined CDR-H3 sequence under teacher forcing. Neither structural coordinates nor experimental binding measurements are provided to the model.

\textbf{In both complexes, we observe a positive association between antigen-directed attention and experimentally measured changes in binding free energy.} Among the measured sites in each complex, the residue receiving the most attention also shows the largest positive $\Delta\Delta G$ (Figure~\ref{fig:attention-binding-energetics}). For 3HFM, seven antigen residues have experimental alanine-substitution measurements, and the Spearman rank correlation between attention and $\Delta\Delta G$ is $\rho = 0.464$. The correspondence is particularly evident at Lys96, which receives the highest attention among the measured residues and exhibits the largest loss of binding affinity upon alanine substitution ($\Delta\Delta G = 6.99$~kcal/mol). This observation is consistent with previous experimental work identifying Lys96 as an energetically important determinant of HyHEL-10 recognition~\citep{pons1999energetic}.

A similar ordering emerges in 1N8Z, for which four antigen residues have experimental measurements. The corresponding rank correlation is $\rho = 0.500$. Phe555 receives the highest attention among these residues and exhibits the largest positive $\Delta\Delta G$ upon alanine substitution. The measured energetic effects in this complex are considerably smaller, however, with all four absolute $\Delta\Delta G$ values below $0.04$~kcal/mol, consistent with the limited effects of these substitutions on trastuzumab binding reported by \citet{epa2013structural}.

Taken together, these observations suggest that attention during scientific sequence generation may reflect aspects of both the spatial organization of molecular recognition and the sensitivity of antibody binding to antigen substitutions. The agreement between attention and experimental measurements is particularly intriguing given that \LOGOSv{} operates directly on discrete scientific sequences without explicit geometric or energetic inputs. This evidence remains preliminary because few residues have been experimentally characterized and each $\Delta\Delta G$ measurement reflects binding of the entire complex. Establishing the generality of this correspondence and disentangling energetic sensitivity from spatial proximity require further investigation.

\input{LOGOS/parameter_attribution}

%% file: LOGOS/parameter_attribution.tex
\begin{figure}[H]
  \centering
  \includegraphics[width=.97\linewidth]{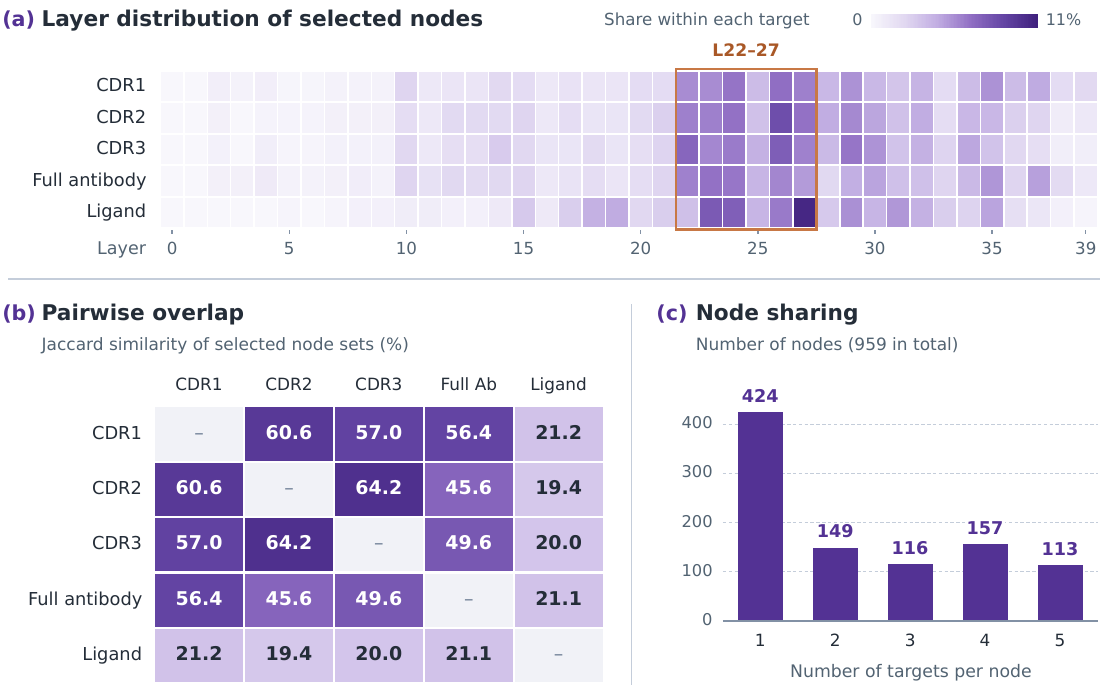}
  \caption{\textbf{Key nodes across five prediction targets in LOGOS v1.5.}
  \textbf{(a)} Fraction of each target's selected nodes in each decoder layer. The outline marks layers 22--27 (zero-based).
  \textbf{(b)} Pairwise Jaccard similarity of the selected sets (intersection size divided by union size).
  \textbf{(c)} Number of distinct nodes selected for exactly one to five targets. Appendix~\ref{app:key-node-maps} shows the full maps.}
  \label{fig:logos-key-nodes}
\end{figure}

\subsubsection{Parameter Attribution across Scientific Tasks}
\label{sec:task-parameter-attribution}

Having examined how \LOGOSv{} distributes attention across input sequences, we next ask whether different scientific tasks rely on overlapping groups of model parameters. We randomly sampled 680 examples from three tasks and analyzed five prediction targets separately. We scored CDR1, CDR2, and CDR3 individually for CDR completion, the entire chain for antibody generation, and the SMILES string for pocket-conditioned ligand generation.

\paragraph{Identifying key nodes.}
For each example $i$, we replay the model's first response under teacher forcing and compute the mean cross-entropy $\mathcal{L}_{ia}$ over the tokens of target $a$. Each node $u$ represents a parameter group, such as an expert. We sum the absolute weight--gradient products over its parameter indices $P_u$,
\[
  m_{iau}=\sum_{j\in P_u}\left|\theta_j\frac{\partial\mathcal{L}_{ia}}{\partial\theta_j}\right|.
\]
We average $m_{iau}$ within groups of similar source sequences, then average the group means to obtain $S_{au}$. For each target and component type, we rank nodes by $S_{au}$ and select as \emph{key nodes} those scoring at least twice the value at the elbow of the curve. Scores reflect local loss sensitivity on the model's own outputs. They do not measure activation frequency or establish causal necessity. See Appendix~\ref{app:key-node-maps} for details.

\paragraph{Selected nodes concentrate in the same layer range.}
In an exploratory scan of all contiguous six-layer windows, layers 22--27 contained the most selected nodes for every target (Figure~\ref{fig:logos-key-nodes}(a)). These layers contain 14.5\% of the 16,360 candidate nodes and account for 33.6--39.4\% of the nodes selected for each target. The union of the five sets covers 6.43\% of all model parameters.

\paragraph{Node sharing across prediction targets.}
Mean Jaccard similarity was 60.6\% across the three pairs of CDR targets. Comparing each CDR target with the full antibody chain gave a mean of 50.5\% across three pairs. The four antibody--ligand pairs averaged 20.4\% (Figure~\ref{fig:logos-key-nodes}(b)). For every CDR target, overlap was higher with full antibody generation than with ligand generation. Shared sequence context may contribute to this pattern. Of the 959 distinct nodes, 113 were selected for all five targets and 424 for only one (Figure~\ref{fig:logos-key-nodes}(c)).

%% file: LOGOS/Conclusion_Future_work.tex
\section{Conclusion and Future Work}
\label{sec:conclusion}
In this work, we present \LOGOSv{}, extending our unified scientific-grammar autoregressive framework from purely scientific-language generation into a unified model for understanding, reasoning, and generation across both scientific and natural languages. Preserving the core modeling principles of LOGOS v1, we incorporate DNA and RNA nucleic-acid modalities upstream, construct a data framework combining cross-language integration with native single-language modeling, and establish a unified two-stage training pipeline covering continued pre-training and joint post-training through systematic exploratory studies. Crucially, \LOGOSv{} demonstrates that scientific language serves not only as a shared symbolic system for representing scientific objects, but also as an explicit reasoning medium connecting natural-language intent with precise cross-modal scientific problem solving. Across three complementary evaluation dimensions---scientific language tasks, natural-language scientific tasks, and general language tasks---\LOGOSv{} achieves comprehensive improvements over the LOGOS v1 series and leads general-purpose baselines by a wide margin while reliably preserving the general linguistic and reasoning capabilities of its base model, providing solid empirical evidence that scientific expertise and general intelligence can coexist within a single foundation model.

Looking ahead, several promising directions remain open for further extending this framework.

\textbf{Verifiable scientific feedback and reinforcement learning.} Current scientific self-distillation relies primarily on offline filtering and supervised iterative training. Coupling scientific-language reasoning directly with physical simulators, computational chemistry evaluators, and wet-lab feedback through reinforcement learning with verifiable scientific rewards offers a promising path toward deeper autonomous exploration and optimization in complex multi-objective scientific design.

\textbf{Complex scientific reasoning and tool-using agents.} Present scientific-language reasoning focuses largely on structured intermediate inference within single-turn tasks. Extending this capability to long-horizon multi-step scientific deliberation---integrated with external scientific databases, simulation software, and experimental planning tools---will help advance the model from an interactive scientific assistant into a discovery agent capable of hypothesis generation and closed-loop verification.

\textbf{Broader modality, task coverage, and geometric information integration.} Having connected nucleic acids, proteins, antibodies, small molecules, chemical reactions, and crystalline materials, future work can extend the unified scientific grammar to cellular and multi-omics states, spectroscopic representations, and broader physical and chemical systems, while expanding toward a wider range of interdisciplinary scientific tasks across drug discovery, synthetic biology, functional materials, and biomedicine. In parallel, integrating explicit three-dimensional geometric information alongside purely sequential discrete interaction modeling may further strengthen performance on tasks highly sensitive to fine-grained spatial structure.

Collectively, these directions point from the current unified foundation model integrating scientific and natural languages toward next-generation general-purpose scientific foundation models capable of autonomous cross-disciplinary reasoning, experimental collaboration, and real-world scientific discovery.

\section*{Responsible use and limitations}

We developed LOGOS to support scientific research, including the design of proteins and small molecules. Researchers can use the sequences, structures or descriptions generated by LOGOS to formulate testable hypotheses about molecular properties and biological function.

The results reported here are specific to the tasks, datasets and evaluation protocols used in this study. Performance may differ for sequences or molecular structures that are poorly represented in the training data. Benchmark scores alone cannot establish whether a candidate has the intended biological activity or is safe for a given application. These properties require independent experimental validation. Model outputs should not serve as the sole basis for clinical or other high-stakes decisions.

We recognise the dual-use potential of generative models in biology and chemistry. LOGOS and its outputs must not be used to develop biological or chemical weapons, make pathogens more dangerous, circumvent biosafety or biosecurity safeguards, or otherwise endanger human health, public safety or the environment.

Researchers should assess the risks of each proposed application, seek appropriate expert review and comply with applicable laws, institutional ethics requirements and biosafety and biosecurity standards.

%% file: LOGOS/appendix.tex
\section{Data Construction and Scientific Grammar Extensions}
\label{app:data}

\newtcolorbox{logosrecord}[1]{colframe=mypurple,colback=blue!10!white,
  colbacktitle=blue!10!white,coltitle=mypurple,fonttitle=\small\bfseries,
  title={#1},boxrule=.55pt,arc=1.7mm,left=2.4mm,right=2.4mm,top=1.5mm,bottom=1.5mm,
  before skip=6pt,after skip=6pt,fontupper=\small\raggedright}
\newcommand{\recfield}[1]{\par\smallskip\noindent{\normalfont\small\bfseries\color{mypurple}#1}\par\nobreak}
\newcommand{\recrow}[1]{\noindent{\ttfamily\small #1\par}}
\newcommand{\appterm}[1]{\par\smallskip\noindent\textbf{#1.}\enspace}
\newcommand{\appmono}[1]{{\mdseries\ttfamily #1}}

\subsection{Pre-training Data Sources}
\label{app:pretraining-sources}

For continued pre-training of LOGOS v1.5, we draw on two corpora. Figure~\ref{fig:logos15-overview}(a) reports the size and composition of each corpus. Section~\ref{sec:mixture_study} compares the ratios at which we sample from them during training.

\appterm{Scientific corpus}Of the 144.38 billion tokens, scientific question--answer pairs account for 35.2\%, scientific entities for 33.7\%, object descriptions for 25.6\%, and scientific papers from PubMed~\citep{sayers2026database} and bioRxiv~\citep{sever2019biorxiv} for 5.5\%. Table~\ref{tab:app-pretraining-sources} lists the principal sources of the scientific records. A single source can contribute to several training streams. For example, we use gene and transcript sequences from NCBI RefSeq both as individual DNA and RNA records and as paired examples of transcription.

\appterm{General-domain corpus}All general-domain data used for continued pre-training (CPT) come from publicly available, open-source datasets. The 250 billion tokens in this corpus cover mathematics (35.1\%), general text (30.8\%), code (22.3\%), STEM (8.4\%), and other sources (3.4\%). Examples include web pages, encyclopedia articles, and instruction-based reasoning tasks.

\begin{minipage}{\linewidth}
\captionsetup{type=table,position=top,skip=5pt}
\renewcommand{\thetable}{A\arabic{table}}
\setcounter{table}{0}
\caption{Scientific data sources for continued pre-training. The first group lists sources of sequences, structures, and reactions. The second identifies upstream resources for descriptions and question--answer pairs~\citep{seo2026thebiocollection}.}
\label{tab:app-pretraining-sources}
\centering\small
\setlength{\tabcolsep}{5pt}\renewcommand{\arraystretch}{1.13}
\begin{tabularx}{\linewidth}{@{}>{\raggedright\arraybackslash}p{.24\linewidth}>{\raggedright\arraybackslash}p{.25\linewidth}>{\raggedright\arraybackslash}X@{}}
\toprule
\textbf{Data type} & \textbf{Source} & \textbf{Content used for training}\\
\midrule
\multicolumn{3}{@{}l}{\textit{Scientific entities and interactions}}\\[3pt]
DNA and RNA & NCBI RefSeq \citep{goldfarb2025refseq} & Gene and transcript sequences across species.\\[3pt]
Proteins & UniRef90 \citep{suzek2015uniref} & Representative sequences from protein clusters.\\[3pt]
Antibodies & Observed Antibody Space (OAS) \citep{olsen2022observed} & Unpaired antibody sequences.\\[3pt]
Small molecules & PubChemQC \citep{nakata2023pubchemqc} & Molecular structures encoded as canonical SMILES strings.\\[3pt]
Chemical reactions & Open Reaction Database \citep{kearnes2021open} and ECReact \citep{probst2022biocatalysed} & Organic and enzyme-catalyzed reactions, respectively, represented in both directions.\\[3pt]
Materials & MOF Database \citep{boyd2019data} & Metal clusters and organic linkers from hypothetical metal--organic frameworks.\\[3pt]
Binding sites & Protein Data Bank \citep{berman2000protein} & Candidate pockets predicted with P2Rank~\citep{krivak2018p2rank} and mapped to residues in the protein sequence.\\[3pt]
Protein--ligand complexes & Q-BioLiP \citep{wei2024q} & Residues surrounding a bound ligand paired with the ligand's SMILES string.\\
\midrule
\multicolumn{3}{@{}l}{\textit{Scientific descriptions and question--answer pairs}}\\[3pt]
Molecular properties and activity & PubChem \citep{kim2025pubchem}, ChEMBL \citep{zdrazil2024chembl}, BindingDB \citep{liu2025bindingdb} & Molecular identifiers, chemical properties, bioactivity, and binding measurements.\\[3pt]
Protein annotations & UniProtKB \citep{uniprot2025uniprot} and AlphaFold DB \citep{bertoni2026alphafolddb} & Protein function and structural features derived from predicted structures.\\[3pt]
Genomic features & GENCODE \citep{frankish2021gencode} and ENCODE \citep{encode2020expanded} & Gene and transcript annotations, regulatory elements, and chromatin accessibility.\\[3pt]
Non-coding RNA & RNAcentral \citep{rnacentral2021rnacentral} and Rfam \citep{kalvari2021rfam} & RNA sequences and family annotations.\\[3pt]
Cells and pathways & CELLxGENE \citep{czi2025cellxgene} and Reactome \citep{milacic2024reactome} & Gene expression in individual cells and curated pathway relationships.\\
\bottomrule
\end{tabularx}
\end{minipage}

\appterm{Corpus composition}The two corpora contain 394.38 billion tokens in total. The general-domain corpus accounts for 63.4\% of this pool and the scientific corpus for 36.6\%. These shares describe the data available before sampling. The training mixture depends on the sampling ratios discussed in Section~\ref{sec:mixture_study}.

Figure~\ref{fig:app-corpus-breakdown} breaks down each corpus by content. Mathematical text (27.6\%), source code (16.5\%), and web pages (15.1\%) together account for 59.2\% of general-domain tokens. In the scientific corpus, protein sequences account for 21.0\% of tokens and descriptions of small molecules for 18.3\%. Questions and answers about protein structure, function, and binding account for a further 12.7\% of scientific tokens.

\begin{figure}[!t]
\captionsetup{position=bottom,skip=5pt}
\edef\savedCorpusFigureCount{\number\value{figure}}
\renewcommand{\thefigure}{A\arabic{figure}}
\setcounter{figure}{0}
\centering
\includegraphics[trim=20bp 48bp 1014bp 14bp,clip,width=.92\linewidth]{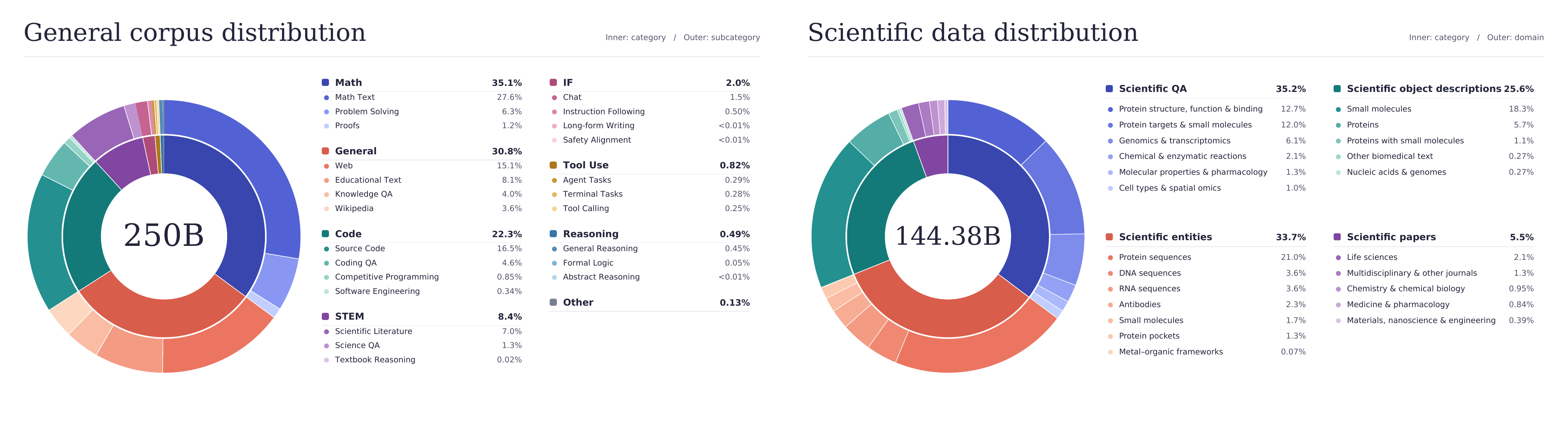}\par
\vspace{4pt}
\includegraphics[trim=1014bp 48bp 20bp 14bp,clip,width=.92\linewidth]{pics/lang250b_science_comparison_domain.pdf}\par
\caption{Token distributions in the general-domain (top) and scientific (bottom) corpora. The inner rings show categories and the outer rings show their subdivisions. Each percentage refers to the entire corpus in its panel. IF denotes instruction following. Totals may differ slightly due to rounding.}
\label{fig:app-corpus-breakdown}
\setcounter{figure}{\savedCorpusFigureCount}
\end{figure}

\subsection{Scientific Grammar and Record Formats}
\label{app:grammar}

Entity boundaries identify the type and extent of a scientific object. Operators specify the relationship between objects. The outer \appmono{<LOGOS>} and \appmono{</LOGOS>} delimiters mark a complete scientific statement. Multiple statements can express successive transformations without changing the syntax of any individual step.

\appterm{Vocabulary extensions}LOGOS v1 already delimits molecules, proteins, antibodies, pockets, and materials, and uses operators such as \appmono{<Search>}, \appmono{<Trans>}, \appmono{<React>}, and \appmono{<ReverseReact>}. Version 1.5 adds paired boundaries for DNA, RNA, peptides, generic sites, IUPAC names, and InChI strings. For example, \appmono{<SiteS>} and \appmono{<SiteE>} delimit a site, while \appmono{<PocketS>} and \appmono{<PocketE>} retain their protein-pocket meaning. The markers \appmono{<Cyclic>}, \appmono{<mask>}, and \appmono{<Recover>} distinguish cyclic topology, masked content, and a recovery operation.

\newpage
\appterm{Three-segment instruction records}The following example illustrates the three-segment format of Section~\ref{sec:sci_to_nl}. The prompt asks which residues form a ligand-binding pocket. The scientific statement marks these residues within the protein sequence, and the answer lists them by chain, amino acid, and position. For brevity, we show only the first 12 residues of chain R and the corresponding answer entries.

\begin{logosrecord}{Binding-site identification \hfill Chain R}
\recfield{Natural-language prompt}
\recrow{Which residues of the protein below constitute a ligand-binding pocket?}
\recrow{Positions are 1-indexed over the sequence as given. Report residues for a single pocket.}
\smallskip
\recrow{Protein (chain R): <ProteinS>SSLLDIIYQLRQ...<ProteinE>}
\smallskip
\recrow{List each binding-site residue by chain, amino acid, and 1-indexed position}
\recrow{(e.g., R:L15), ordered by position.}
\recfield{Scientific-language reasoning}
\recrow{<LOGOS><ProteinS>SSLLDIIYQLRQ...<ProteinE>}
\recrow{<Search><ProteinS>SSLLDI\textcolor{mypurple}{<PocketS>I<PocketE>}YQ\textcolor{mypurple}{<PocketS>L<PocketE>}RQ...<ProteinE></LOGOS>}
\recfield{Final answer}
\recrow{Answer: \textcolor{mypurple}{R:I7}, \textcolor{mypurple}{R:L10}, ...}
\end{logosrecord}

Positions 6 and 7 of chain R are both isoleucines. The pocket markers enclose only the second, so the first entry in the answer is \appmono{R:I7}. The next marked residue is leucine at position 10 (\appmono{R:L10}). The two intervening residues remain visible in the scientific statement and are omitted from the answer.

\appterm{Native scientific records}In Section~\ref{sec:pure_science}, each record consists of one scientific statement. No instruction or answer field is appended. The molecule and protein below are complete records. Ellipses in the two nucleic-acid excerpts mark omitted characters and do not occur in the source strings.

\begin{logosrecord}{Native scientific corpora}
\recrow{<LOGOS><MoleculeS>CC(=O)O<MoleculeE></LOGOS>}
\recrow{<LOGOS><ProteinS>TSCCGAPSTNG<ProteinE></LOGOS>}
\recrow{<LOGOS><DNAS>ATAGCCCTAACAAA...ATGCCGGAAGTAG<DNAE></LOGOS>}
\recrow{<LOGOS><RNAS>AUGGUUCAAAUAAA...UACAAAGGAUUGA<RNAE></LOGOS>}
\end{logosrecord}

A single material can have several components. In the complete record below, one pair of material boundaries encloses a metal unit and three molecular components. Each component retains its own boundaries, so the reader can recover the grouping without inferring it from line breaks.

\begin{logosrecord}{Native scientific corpora \hfill A multicomponent material}
\recrow{<LOGOS><MaterialS><MetalS>[Cu][Cu]<MetalE>}
\recrow{<MoleculeS>C(=O)(C\#C/C=C(/C\#CC(=O)[O])\textbackslash{}O)[O]<MoleculeE>}
\recrow{<MoleculeS>c1c(ccc2c1nc(c(n2)F)O)F<MoleculeE>}
\recrow{<MoleculeS>C(=O)(c1cc(c(C(=O)[O])c2ccc(c(c12)F)F)O)[O]<MoleculeE>}
\recrow{<MaterialE></LOGOS>}
\end{logosrecord}

\subsection{Reasoning Records and Synthetic Supervision}
\label{app:reasoning-data}

For the instruction records in Section~\ref{sec:nl_to_sci}, we start with an existing question and answer. When the source specifies a relationship between entities, we insert the corresponding scientific statements between the two, preserving the original entity strings. Free-text records can instead mark an entity in place without adding an instruction. During continued pre-training the entire sequence contributes to the next-token objective. In post-training the user request is the conditioning context, and the scientific statements and final answer form the supervised response.

In scientific self-distillation (Section~\ref{sec:self_distill_study}), LOGOS v1-8B supplies candidate outputs for four tasks. We retain the original input alongside each selected response and distinguish teacher-generated targets from source annotations.

\clearpage
\section{Evaluation Protocols and Detailed Metrics}
\label{app:evaluation}

\subsection{Scientific Language Tasks}
\label{app:scientific-protocol}

\appterm{Baselines}{\emergencystretch=3em Table~\ref{tab:scientific-language-results} compares LOGOS v1.5 with Qwen3.5-35B-A3B~\citep{qwen35modelcard2026}, DeepSeek-V4.1-Flash \citep{deepseekai2026deepseekv41flash}, and the 1B, 3B, and 8B variants of LOGOS v1 across six tasks.\par}

For pocket-conditioned ligand design, the baselines are 3DSBDD~\citep{luo20213d}, GraphBP~\citep{liu2022generating}, DiffBP~\citep{lin2025diffbp}, D3FG~\citep{lin2023functional}, DecompDiff~\citep{guan2023decompdiff}, Pocket2Mol~\citep{peng2022pocket2mol}, TargetDiff~\citep{guan20233d}, TamGen~\citep{wu2024tamgen}, and NatureLM ($8\times7$B)~\citep{xia2025nature}.

For binding-site identification, the five structure-based predictors are Fpocket~\citep{le2009fpocket}, SiteHound~\citep{hernandez2009sitehound}, MetaPocket 2.0~\citep{zhang2011identification}, DeepSite~\citep{jimenez2017deepsite}, and P2Rank~\citep{krivak2018p2rank}.

The retrosynthesis baselines are LocalRetro~\citep{chen2021deep}, R-SMILES~\citep{zhong2022root}, EditRetro~\citep{han2024retrosynthesis}, and NatureLM (1B, 8B, and $8\times7$B)~\citep[Table~7]{xia2025nature}. For unconditional MOF generation, we compare with MOFDiff~\citep{fu2024mofdiff} and MOFFlow-2~\citep[Table~3]{kim2026flexible}.

For both de novo antibody design from antigen and antigen-conditioned CDR design, we compare with ProtT5~\citep{elnaggar2022prottrans}, ProGen2~\citep{nijkamp2023progen2}, ProGen3~\citep{bhatnagar2025scaling}, and ProtGPT3~\citep{garibbo2026protgpt3}.

\begingroup
\setlength{\parskip}{0pt}
\setlength{\baselineskip}{13pt}
\appterm{Pocket-conditioned ligand design}We evaluate pocket-conditioned ligand design on PDBBind~\citep{wang2005pdbbind}. The Vina score is reported in kcal/mol, with lower values indicating more favorable predicted binding. QED measures drug-likeness, SAS measures rescaled synthetic accessibility, LogP characterizes lipophilicity, and LPSK counts the Lipinski criteria satisfied. Higher QED, SAS, and LPSK are preferred. LogP is reported on its original scale.

\appterm{Binding-site identification}On COACH420~\citep{yang2013protein} and HOLO4K~\citep{schmidtke2010large}, $n$ denotes the number of annotated ligands for a protein. A ligand is considered successfully identified if any of the top-$k$ predicted pocket centers lies within 4~\AA{} of any of its atoms. The hit rate is calculated as the proportion of reference ligands successfully identified at each cutoff, with each ligand counted at most once. The model receives only sequence inputs, while structural coordinates are used for evaluation.

\appterm{Retrosynthesis}On USPTO-50K~\citep{lowe2012extraction,schneider2016s}, candidate responses for each target product are ranked by increasing perplexity, preserving the original order in the case of ties and retaining duplicate candidates. Predictions are evaluated by comparing the canonicalized reactant SMILES sets against the reference sets, making the evaluation invariant to reactant ordering. Top-$k$ accuracy is defined as the proportion of target products for which at least one of the top-$k$ candidates matches the reference.

\appterm{Unconditional material generation}Following the MOFFlow-2 protocol~\citep{kim2026flexible}, Valid is the fraction of generated metal--organic frameworks that pass the validity checks. VNU counts valid structures whose identifiers are absent from the training collection, retaining one occurrence of each distinct identifier. Its denominator is the total number of generations. NBB measures the fraction of all generated structures that are valid and contain at least one building block absent from the training collection.

\appterm{De novo antibody design from an antigen}We evaluate sequence identity using IMGT-defined region boundaries, aligning corresponding regions independently. For a group of regions $R$, sequence identity is calculated as the ratio of identical residue pairs to all alignment columns across $R$. Framework identity and CDR identity are computed by pooling the respective regions, while CDR3 identity is evaluated separately. The resulting percentages are averaged across references with the required regional annotations.

\appterm{Antigen-conditioned CDR design}For each CDR loop, amino acid recovery (AAR) is defined as the percentage of alignment columns containing identical residues. We report the mean AAR separately for H1--H3 and L1--L3 across the corresponding heavy-chain and light-chain references. Invalid responses receive zero credit.\par
\endgroup

\newpage
\subsection{Natural-Language Scientific Tasks}
\label{app:biocollection-protocol}

\appterm{Baselines}{\emergencystretch=3em Table~\ref{tab:biocollection-results} compares LOGOS v1.5 with Qwen3.5-35B-A3B \citep{qwen35modelcard2026}, Qwen3.8-27B \citep{qwen2026qwen38}, Qwen3.8-Max \citep{qwen2026qwen38max}, DeepSeek-V4.1-Flash \citep{deepseekai2026deepseekv41flash}, and \mbox{TheBioCollection}~\citep{seo2026thebiocollection}.\par}

\begingroup
\newcommand{\BCentry}[3]{%
  \begingroup
  \def\BCtitle{#1}%
  \def\BCinstruction{#2}%
  #3\par
  \endgroup}
\newcommand{\BCqa}[3]{%
  \begin{logosrecord}{\BCtitle\hfill Test item #1}
  \recrow{\BCinstruction}
  \recfield{Query}
  \recrow{#2}
  \recfield{Answer}
  \recrow{#3}
  \end{logosrecord}\ignorespaces}
\newcommand{\BCmetricwidth}{.255\linewidth}
\newcommand{\BCmetriclabel}[2]{\textbf{#1}\,\ensuremath{#2}.}
\newcommand{\BCmetric}[3]{%
  \par\begingroup\raggedright
  \setlength{\parskip}{2pt plus .5pt minus .8pt}%
  \noindent\hangindent=\BCmetricwidth\hangafter=1\relax
  \makebox[\BCmetricwidth][l]{\BCmetriclabel{#1}{#2}}#3\par
  \endgroup}
\newcommand{\BCsinglemetric}[3]{%
  \par\noindent\BCmetriclabel{#1}{#2}\enspace #3\par}
\subsubsection{Small molecules}
\begin{logosrecord}{Molecule Description \hfill Test item 297320}
\recrow{Generate a molecular structure in SMILES from a text description of its properties, structure, or origin.}
\recfield{Query}
\recrow{The molecule appears as colorless crystals. Insoluble in water.}
\recfield{Answer}
\recrow{CC(=O)Nc1ccccc1C}
\end{logosrecord}
\noindent Several compounds fit this description. The evaluator uses the molecule shown as its reference.

\noindent\textbf{Metrics.}\enspace Validity uses all 100 items. Edit distance and fingerprint similarities are averaged over pairs of valid structures. A Tanimoto score of 1 indicates identical fingerprints.
\BCmetric{Validity}{\uparrow}{Percentage of predictions that RDKit parses and canonicalizes.}
\BCmetric{SMILES Levenshtein}{\downarrow}{Edit distance between canonical SMILES strings.}
\BCmetric{MACCS Tanimoto}{\uparrow}{Similarity of MACCS structural keys.}
\BCmetric{Morgan Tanimoto}{\uparrow}{Similarity of radius-two Morgan count fingerprints.}

\BCentry{Molecule Recognition}
{Answer a structural question about an input SMILES in two fields. The question determines the meaning of each field.}
{\BCqa{000006}{Count the ester groups and list their atom indices.\par\noindent input SMILES: C(=CCC=CCC)CC=CC\allowbreak{}C=CCC=CCCCC(OCC(\allowbreak{}OC(CCCCCCCC=CCC=\allowbreak{}CCC=CCC)=O)COC(=\allowbreak{}O)CCCCCCCC=CCC=C\allowbreak{}CCCCC)=O}{result\_1: 3; result\_2: [[18, 19, 20, 21, 64], [22, 23, 24, 25, 42], [43, 44, 45, 46, 47]]}}

\noindent\textbf{Metrics.}\enspace Each score is a percentage over 100 items. The evaluator normalizes text and compares parseable lists as structured objects. Unparseable responses earn zero credit.
\BCmetric{First field EM}{\uparrow}{Exact agreement on \texttt{result\_1}, the ester count in item \texttt{000006}.}
\BCmetric{Second field EM}{\uparrow}{Exact agreement on \texttt{result\_2}, the complete list of atom-index groups in that item.}
\BCmetric{Both fields EM}{\uparrow}{Both fields match in the same response (see Appendix~\ref{app:case-failure}).}

\BCentry{Forward Synthesis}
{Predict the product SMILES from the reactant and reagent SMILES.}
{\BCqa{000000001}{Predict the product SMILES.\par\noindent input SMILES: C1CCOC1.CCN(CC)C\allowbreak{}C.CS(=O)(=O)Cl.C\allowbreak{}S(C)=O.N[C@@H]1C\allowbreak{}C2=CC=C(CN3C=C(C\allowbreak{}O)C(C(F)(F)F)=N3\allowbreak{})C=C2C1}{CS(=O)(=O)N[C@@H\allowbreak{}]1CC2=CC=C(CN3C=\allowbreak{}C(CO)C(C(F)(F)F)\allowbreak{}=N3)C=C2C1}}

\noindent\textbf{Metrics.}\enspace We use the same validity, edit distance, and fingerprint metrics as for Molecule Description, removing stereochemistry before canonicalization.
\BCsinglemetric{Canonical EM}{\uparrow}{Percentage of all 100 products that match by InChI. If conversion raises an exception, the evaluator compares canonical SMILES.}

\subsubsection{Protein binders}
\BCentry{Binder Design}
{Generate an amino acid sequence for a specified target and any accompanying constraints. The test set contains 50 protein targets and 50 small-molecule targets.}
{\BCqa{ppi\_binder\_000}{Generate a 204-residue binder for the specified region of the supplied 250-residue target protein.}{SIMSYNGGAVMAMKGK\allowbreak{}NCVAIAADRRFGIQAQ\allowbreak{}MV...} This excerpt is from the 204-residue model output. There is no unique reference sequence.}

\noindent\textbf{Metrics.}\par\nobreak
\BCmetric{Nondegeneracy}{\uparrow}{Of 100 inputs, let $D$ be the number of valid predictions flagged for low complexity, including long runs or repeated motifs. The reported percentage is $100-D$. Invalid predictions do not increase $D$.}
\BCmetric{Complex pLDDT}{\uparrow}{Mean predicted confidence in local structure across the complex, on a 0--100 scale.}
\BCmetric{ipTM}{\uparrow}{Predicted confidence in the relative placement of binding partners at the interface, on a 0--1 scale.}
\noindent The means cover complexes with a folding prediction. Both metrics measure confidence in the predicted structure. Binding affinity requires independent experimental evidence.

\subsubsection{DNA and RNA annotation}
Each input contains the annotated feature. Coordinates are one-based and inclusive.

\noindent\textbf{Shared metrics.}\enspace Each task reports the percentage of its 100 items that meet each matching rule. For a field group to earn credit, every field in that group must match in the corresponding record.
\BCmetric{Full JSON EM}{\uparrow}{All field values and list ordering must agree. Object-key order and formatting whitespace are ignored.}
\BCmetric{Coordinate EM}{\uparrow}{All coordinates in the task-specific group must match exactly.}
\BCmetric{Categorical EM}{\uparrow}{Every categorical value must match after text normalization.}
\BCmetric{Subsequence EM}{\uparrow}{The entire sequence field must match character by character. The evaluator distinguishes T from U.}
\par\smallskip\noindent\begin{minipage}{\linewidth}\small
\begin{tabularx}{\linewidth}{@{}l>{\raggedright\arraybackslash}XXl@{}}\toprule
Task & Coordinate fields & Categorical fields & Sequence field\\\midrule
cCRE & \texttt{start, end} & \texttt{label} & \texttt{subsequence}\\
Open Chromatin & \texttt{start, end, summit\_position} & \texttt{assay, biosample} & \texttt{subsequence}\\
Splice & \texttt{position, motif\_start, motif\_end} & \texttt{site\_type, strand} & \texttt{subsequence}\\
Rfam & \texttt{start, end} & \texttt{rfam\_id, family\_name} & \texttt{subsequence}\\
Anticodon & \texttt{start, end} & \texttt{amino\_acid, anticodon} & \texttt{subsequence}\\\bottomrule
\end{tabularx}\end{minipage}\par\smallskip

\BCentry{cCRE}
{Locate a candidate cis-regulatory element in a DNA sequence and assign its regulatory class.}
{\BCqa{ccre/000}{Locate and classify the cCRE in human DNA beginning TCAAAAGAAAAAATAT\allowbreak{}ATATATATA...}{label=dELS, start=151, end=354, subsequence=CATT\allowbreak{}AGGACATACTACAAAG\allowbreak{}TCACT...}}

\BCentry{Open Chromatin}
{Locate an accessibility peak and its summit in DNA from a specified cellular context.}
{\BCqa{open\_chromatin/000}{Annotate the accessibility peak and summit in the K562 DNA sequence beginning AGTGTGCTCACAGGAA\allowbreak{}AAGTATGT...}{assay=ATAC-seq, biosample=K562, start=151, end=453, summit\_position=331, subsequence=GCTT\allowbreak{}CCTGTGCTAGAAGCCA\allowbreak{}AGGTT...}}

\BCentry{Splice}
{Identify the splice boundary, site type, strand, and two-base motif in a DNA sequence.}
{\BCqa{splice/000}{Annotate the splice site in the supplied DNA sequence near DAB2IP.}{\{"splice\_sites": [\{"motif\_end": 152, "motif\_start": 151, "position": 151, "site\_type": "acceptor", "strand": "+", "subsequence": "AG"\}]\}}}

\BCentry{Rfam}
{Identify the RNA family represented in the input and locate its annotated element.}
{\BCqa{rfam\_hit/000}{Identify and locate the Rfam element in the following RNA.\par\noindent input RNA: GGAGAGAUGGCGGAGG\allowbreak{}UGGUCGAUCGUGUCUG\allowbreak{}ACUUGAAAUCAGAAGA\allowbreak{}ACUUUAACAGGUUCCG\allowbreak{}UGGGUUCGAAUCCCAC\allowbreak{}UCUCUCCU}{rfam\_id=RF00005, family\_name=tRNA, start=1, end=72, subsequence=GGAG\allowbreak{}AGAUGGCGGAGGUGGU\allowbreak{}...}}

\BCentry{tRNA Anticodon}
{Locate the anticodon in a tRNA and identify its associated amino acid.}
{\BCqa{trna\_anticodon/000}{Locate the anticodon and identify the amino acid for the following tRNA.\par\noindent input RNA: UCCGGGAUUGUGUAGU\allowbreak{}GGUAGCACGUGUGACU\allowbreak{}CUGAAUCACAUAGCCU\allowbreak{}AGGUUCGAAUCCUAGU\allowbreak{}CCCGGAGCCA}{\{"anticodons": [\{"amino\_acid": "Gln", "anticodon": "CUG", "end": 35, "start": 33, "subsequence": "CUG"\}]\}}}
\noindent In the tRNA example, a prediction with the correct positions and both copies of \texttt{CUG} but the wrong amino acid earns coordinate and subsequence credit only.

\appterm{Reading the field-level scores}The cCRE task illustrates why complete records and individual fields are scored separately. In item \appmono{ccre/001}, LOGOS v1.5 returns the correct interval and all 285 characters of the annotated subsequence. The predicted label differs from the reference, so only the coordinate and subsequence checks pass.

\begin{logosrecord}{A partial match in the cCRE task \hfill Test item 001}
\begin{tabular*}{\linewidth}{@{}l@{\extracolsep{\fill}}lll@{}}
\textbf{Field} & \textbf{Reference} & \textbf{Prediction} & \textbf{Outcome}\\
\midrule
Start and end & 151--435 & 151--435 & Match\\
Category & \appmono{dELS} & \appmono{pELS} & Mismatch\\
Subsequence & 285 characters & Identical string & Match\\
\end{tabular*}
\end{logosrecord}

Across all 100 cCRE queries, the model matches all fields in 26 cases. In 60 additional cases the label is the only error. Together these groups account for all 86 exact subsequence matches. Five further responses recover the coordinates but differ in the extracted string, bringing coordinate EM to 91\%. The gap between coordinate and full-record accuracy therefore arises primarily from classification errors.

\endgroup

\newpage
\subsection{General Language Tasks}
\label{app:general-protocol}

\appterm{Baselines}Table~\ref{tab:general-retention} compares LOGOS v1.5 with five models from the Qwen3.5 family (0.8B, 2B, 4B, 9B, and 35B-A3B)~\citep{qwen2026qwen35collection}. The three scientific baselines are BioMatrix~\citep{pei2026biomatrix}, TheBioCollection~\citep{seo2026thebiocollection}, and Coatl-1~\citep{recension2026coatl}.

Table~\ref{tab:app-general-metrics} specifies the unit of evaluation for each benchmark in Table~\ref{tab:general-retention}. A prompt can have several constraints, and a claim can have several cited abstracts.

\begin{minipage}{\linewidth}
\captionsetup{type=table,position=top,skip=4pt}
\renewcommand{\thetable}{B\arabic{table}}
\setcounter{table}{0}
\caption{Evaluation units and primary metrics for general language tasks. The final column specifies what must be correct for an item to receive credit.}
\label{tab:app-general-metrics}
\centering\small
\setlength{\tabcolsep}{4pt}\renewcommand{\arraystretch}{1.15}
\begin{tabularx}{\linewidth}{@{}lrl>{\raggedright\arraybackslash}X@{}}
\toprule
\textbf{Benchmark} & \textbf{Items} & \textbf{Metric} & \textbf{Scoring rule}\\
\midrule
GSM8K & 1,319 & Accuracy & Final numerical answer matches the reference.\\
MATH-500 & 500 & Accuracy & Final expression is mathematically equivalent to the reference.\\
HumanEval & 164 & Pass@1 & One completion passes the original unit tests.\\
IFEval & 541 & Strict prompt accuracy & All constraints in the prompt are satisfied.\\
MMLU-Pro & 12,032 & Accuracy & The selected option matches the answer key.\\
GPQA-Diamond & 198 & Accuracy & The selected option is correct for the given ordering.\\
PubMedQA & 1,000 & Accuracy & The predicted decision matches the expert label.\\
SciFact & 339 & Pair accuracy & The verdict is correct for the claim and cited abstract.\\
\bottomrule
\end{tabularx}
\end{minipage}

\appterm{Mathematics and code}GSM8K~\citep{glbenchgsm} uses four worked examples. The scorer removes thousands separators and compares the extracted final number with the reference. MATH-500~\citep{glbenchmath,glbenchmathsubset} requests a boxed answer and permits equivalent mathematical forms. HumanEval~\citep{glbenchhe} scores one program per problem against the original test suite. A completion receives no partial credit for passing a subset of tests.

\appterm{Instruction following and knowledge}IFEval~\citep{glbenchife} contains 834 verifiable instructions across 541 prompts. The strict prompt-level score gives a prompt with several requirements the same weight as a prompt with one. MMLU-Pro~\citep{glbenchmmlu} uses five validation examples from the corresponding subject. The aggregate pools correct answers over all test questions across the 14 subjects, so larger subjects contribute more questions.

\appterm{Scientific reasoning and evidence}GPQA-Diamond~\citep{glbenchgp} uses one answer per question. PubMedQA~\citep{glbenchpqa} uses the full expert-labeled collection and compares the response with one of three labels, \emph{yes}, \emph{no}, or \emph{maybe}. For SciFact~\citep{glbenchsf}, the 300 development claims yield 339 claim--abstract pairs. Given a cited abstract, the model classifies the evidence as supporting the claim, refuting it, or providing insufficient information. This score measures classification with supplied evidence. Document retrieval and rationale selection are outside its scope.

\subsection{Sequence Likelihood and Score Aggregation}
\label{app:score-aggregation}

\appterm{Perplexity}Figure~\ref{fig:nsc_perplexity} uses a common sample of 5,000 records per modality, drawn uniformly without replacement. We verified that the three tokenizers give the same token sequence for each entity body. The opening delimiters provide context. Only body tokens, including the first one, contribute to the loss. All sequences are scored at full length. For record $i$ of length $L_i$, with prefix $c_i$ and body $x_i$, the reported statistic is
\[
  \overline{\mathrm{PPL}} =
  \frac{1}{N}\sum_{i=1}^{N}
  \exp\left[-\frac{1}{L_i}\sum_{t=1}^{L_i}
  \log p_\theta(x_{i,t}\mid c_i,x_{i,<t})\right],
  \qquad N=5{,}000.
\]
Each record has equal weight. Pooling the log probabilities before exponentiation would instead give longer sequences more weight.

\appterm{Sequence-order control}Figure~\ref{fig:nsc_next_amino_acid} compares 3,340 matched pairs from 167 Pfam families~\citep{tu2026claudeprotein}. We compute Top-1 accuracy separately for the original and shuffled prefixes and subtract the latter from the former. This difference, in percentage points, isolates the contribution of sequence order at fixed residue composition.

\appterm{Mixture comparisons}The reference in Figure~\ref{fig:mixture_study} is the 3:1 continued pre-training mixture with a post-training ratio of 0.25. In panel~(c), each row represents a model setting. Reading across a row separates changes in the task-group means from changes on individual benchmarks. For instance, the general language mean is 79.52 for the reference and 78.11 for the selected setting. The 1.41-point difference is an average over the eight benchmarks and need not hold for any one of them.

\appterm{Overview and ranks}Figure~\ref{fig:benchmark-overview} plots one measure per task. From left to right, the scientific language panel shows Vina, COACH420 Top-$n$, retrosynthesis Top-1, VNU, CDR3 identity, and H3 AAR. The natural-language scientific panel follows the metric choices in Table~\ref{tab:explore_transfer}. The plot uses $-10$ times Vina and multiplies Morgan Tanimoto and ipTM by 100. These display transformations leave the values in the result tables unchanged. In Table~\ref{tab:explore_scale}, we rank models separately on Vina, H3, L3, and VNU, then average the four ranks. Lower Vina and higher values of the other three metrics receive better ranks.

\appterm{Differences and averages}Table~\ref{tab:explore_transfer} subtracts the score without scientific interaction data from the score with these data. Differences in EM are in percentage points, whereas Morgan Tanimoto and ipTM retain their original units. In Table~\ref{tab:general-retention}, each of the eight benchmarks contributes one eighth of the mean regardless of its size. The difference for model $m$ is $\Delta_m=\mathrm{Avg.}_m-\mathrm{Avg.}_{\mathrm{LOGOS\ v1.5}}$. For example, the base model has an average of 87.91 and LOGOS v1.5 has an average of 81.50, yielding $+6.41$ points for the base model.

\section{Additional Case Studies}
\label{app:cases}
We selected three examples from the recorded LOGOS v1.5 responses after scoring. A short retrosynthesis response illustrates how the final answer relates to a scientific statement. Two questions about the same type of ring then separate counting from localization. We include the corresponding test-set counts to show how frequently these outcomes occur.

\subsection{A Scientific Statement and Its Final Answer}
\label{app:case-reaction}

\begin{logosrecord}{Retrosynthesis \hfill USPTO-50K, test record 1,919 (one-based)}
\recfield{Prompt}
\recrow{Given the product below, predict plausible reactants in a single retrosynthetic step.}
\recrow{Report one plausible reactant set for a single retrosynthetic step.}
\recrow{Product: <MoleculeS>CCCCCCC(C)O<MoleculeE>}
\recrow{Report the reactant SMILES for this single step.}
\recfield{Model output}
\recrow{<LOGOS><MoleculeS>CCCCCCC(C)O<MoleculeE>}
\recrow{<ReverseReact><MoleculeS>CCCCCCC(C)=O<MoleculeE></LOGOS>}
\recrow{Answer: <MoleculeS>CCCCCCC(C)=O<MoleculeE>}
\recfield{Reference}
\recrow{<MoleculeS>CCCCCCC(C)=O<MoleculeE>}
\end{logosrecord}

The scientific statement repeats the product to the left of \appmono{<ReverseReact>} and places the predicted reactant to its right. The final answer reproduces the latter string exactly.

\newpage
\subsection{Correct Count and Atom Assignment}
\label{app:case-recognition}

The following two queries ask for the number of furan rings and the atom indices of each ring. Both fields are required. Atom indices follow the input order and start at zero. The boxes give the scored query and the full model answer. The shared prompt template and all six demonstrations are reproduced below.

\begin{logosrecord}{Molecule recognition \hfill MolLangBench, test item 000870}
\recfield{Scored query}
\recrow{Analyze the molecule and answer exactly in this format: result\_1: <value>; result\_2: <value>.}
\recrow{SMILES: <MoleculeS>c1c(CC)oc([C@@H](c2n[nH]cc2)N)c1<MoleculeE>}
\recrow{Task: furan}
\recrow{Note: result\_1: number of furans; result\_2: furan atom indices}
\recfield{Model output and matching reference}
\recrow{Answer:}
\recrow{result\_1: 1; result\_2: [[0, 1, 4, 5, 13]]}
\end{logosrecord}

Both fields match the reference. The five ring atoms are separated in the SMILES string. The atom at index 13 closes the ring that begins at index 0. The intervening branch after index 5 lies outside the ring, so returning five consecutive indices would fail the second field.

\subsection{Correct Count with a Localization Error}
\label{app:case-failure}

\begin{logosrecord}{Molecule recognition \hfill MolLangBench, test item 000981}
\recfield{Scored query}
\recrow{Analyze the molecule and answer exactly in this format: result\_1: <value>; result\_2: <value>.}
\recrow{SMILES: <MoleculeS>c1(C(N2Cc3c(cccc3)CC2)CNC(C(NCc2ccco2)=O)=O)occc1<MoleculeE>}
\recrow{Task: furan}
\recrow{Note: result\_1: number of furans; result\_2: furan atom indices}
\recfield{Model output}
\recrow{Answer:}
\recrow{result\_1: 2; result\_2: [[0, \textcolor{darkorange}{\underline{24}}, 25, 26, 27], [18, 19, 20, 21, 22]]}
\recfield{Reference}
\recrow{result\_1: 2; result\_2: [[0, 25, 26, 27, \textcolor{mypurple}{\underline{28}}], [18, 19, 20, 21, 22]]}
\end{logosrecord}

The model reports two rings and recovers the entire second index list. In the first list, the prediction includes index 24 in place of index 28. The evaluator credits the count. A single misplaced atom invalidates the complete index field and hence the joint answer.

\appterm{Agreement across fields}For 36 of the 100 molecular recognition queries, exactly one field matches. The off-diagonal counts in Table~\ref{tab:app-field-agreement} distinguish the two possible errors. The error in item \appmono{000981} falls in the larger group, where the first field matches but the second does not.

\begin{minipage}{\linewidth}
\captionsetup{type=table,position=top,skip=4pt}
\renewcommand{\thetable}{C\arabic{table}}
\setcounter{table}{0}
\caption{Joint distribution of field-level matches for LOGOS v1.5 on the 100 molecule recognition queries in Table~\ref{tab:biocollection-results}. The two fields have task-specific meanings. For the furan examples they are the ring count and the atom indices.}
\label{tab:app-field-agreement}
\centering\small
\setlength{\tabcolsep}{5pt}\renewcommand{\arraystretch}{1.10}
\begin{tabular*}{.94\linewidth}{@{}l@{\extracolsep{\fill}}rrr@{}}
\toprule
& \textbf{Second field correct} & \textbf{Second field incorrect} & \textbf{Total}\\
\midrule
First field correct & \textbf{50} & 28 & 78\\
First field incorrect & 8 & 14 & 22\\
\midrule
Total & 58 & 42 & 100\\
\bottomrule
\end{tabular*}
\end{minipage}

\begingroup\setlength{\smallskipamount}{1.5pt}
\appterm{Prompt reconstruction}The two recognition prompts share the same instructions but use different demonstrations. The template below specifies the repeated text. Substitute the demonstration inputs and outputs in the order listed, followed by the corresponding scored query. The repeated \appmono{Answer:} line in each demonstration is present in the evaluated prompt. Line wrapping is for display only.

\begin{logosrecord}{Molecule recognition prompt template}
\recfield{Opening line}
\recrow{You are given examples from the same task. Follow the answer format shown.}
\recfield{Demonstration block, repeated for n = 1, 2, 3}
\recrow{Example [n]}
\recrow{Question:}
\recrow{Analyze the molecule and answer exactly in this format: result\_1: <value>; result\_2: <value>.}
\recrow{SMILES: <MoleculeS>[SMILES]<MoleculeE>}
\recrow{Task: furan}
\recrow{Note: result\_1: number of furans; result\_2: furan atom indices}
\recrow{Answer:}
\recrow{Answer:}
\recrow{[demonstration answer]}
\recfield{Scored block}
\recrow{Now answer the next question. Return only the answer, following the format shown in the examples.}
\recrow{Question:}
\recrow{[scored query]}
\recrow{Answer:}
\end{logosrecord}
\begin{logosrecord}{Demonstrations for item 000870}
\recfield{1.\enspace Demonstration 000856}
\recrow{c1oc(C2=NN(c3ccccc3)[C@H](c3ccco3)C2)cc1}
\recrow{result\_1: 2; result\_2: [[0, 1, 2, 19, 20], [13, 14, 15, 16, 17]]}
\recfield{2.\enspace Demonstration 000863}
\recrow{C1COCCC1(c1c(F)cc(F)cc1)C(=NCc1ccoc1)O}
\recrow{result\_1: 1; result\_2: [[17, 18, 19, 20, 21]]}
\recfield{3.\enspace Demonstration 000957}
\recrow{C(CCC)CCN=C(CS(=O)(=O)Cc1nc(-c2ccc(F)cc2)oc1)O}
\recrow{result\_1: 0; result\_2: []}
\end{logosrecord}
\begin{logosrecord}{Demonstrations for item 000981}
\recfield{1.\enspace Demonstration 000911}
\recrow{c1ccc(-c2ccccc2N(c2ccccc2-c2ccc(-c3ccccc3)cc2)c2cccc3oc4ccccc4c32)c2oc3ccccc3c12}
\recrow{result\_1: 2; result\_2: [[33, 34, 35, 40, 41], [42, 43, 44, 49, 50]]}
\recfield{2.\enspace Demonstration 000925}
\recrow{o1nc(C(=O)N2CC(N3C(=O)CN=C3O)C2)cc1C}
\recrow{result\_1: 0; result\_2: []}
\recfield{3.\enspace Demonstration 000938}
\recrow{C1(N(Cc2ccc(C3CC3C)o2)CC(O)=Nc2c(Cl)cccc2Cl)CC1}
\recrow{result\_1: 1; result\_2: [[3, 4, 5, 6, 11]]}
\end{logosrecord}

\endgroup
\section{Attention and Parameter Attribution}
\label{app:cases-d}

\begingroup
\setlength{\parskip}{3pt plus 1pt minus 1pt}
\setlength{\baselineskip}{13pt}
\setlength{\abovedisplayskip}{5pt plus 1pt minus 2pt}
\setlength{\belowdisplayskip}{5pt plus 1pt minus 2pt}
\input{LOGOS/appendix_attention}

\renewcommand{\thetable}{D\arabic{table}}
\setcounter{table}{0}
\input{LOGOS/appendix_key_nodes}
\endgroup

\section{Detailed configurations}
\label{app:detailed-configurations}
\begingroup
\renewcommand{\thetable}{E\arabic{table}}
\def\theHtable{appE.\arabic{table}}
\setcounter{table}{0}

\subsection{Continued Pre-training}
\label{app:logos-cpt-config}

The two phases of continued pre-training took a total of seven days on 2,048 NVIDIA A800 GPUs.

\textbf{Main CPT.}\enspace We start from Qwen3.5-35B-A3B and randomly initialize only the embeddings for the new scientific tokens. We train the model to predict the next token across the four data streams described in Section~\ref{sec:data}. After 1,000 warmup steps, we hold the learning rate constant at $1\times 10^{-5}$ for the remainder of the main phase.

\textbf{Annealing.}\enspace We resume next-token prediction from the main CPT checkpoint. We warm up the learning rate to $1\times 10^{-5}$ over 1,000 steps, then use cosine decay to reduce it to $1\times 10^{-6}$. The resulting checkpoint serves as the starting point for post-training. In the mixture study (Section~\ref{sec:mixture_study}), we apply this annealing phase to the checkpoint trained with a $9{:}1$ science-to-general ratio.

\subsection{Post-training}
\label{app:logos-sft-config}

We perform one epoch of supervised fine-tuning (SFT) across three task groups. These cover scientific sequence generation and transformation, scientific question answering and prediction in natural language, and general instruction following and reasoning. We include examples obtained through scientific self-distillation (Section~\ref{sec:self_distill_study}). For examples with a scientific reasoning trace, the target sequence contains both the trace and the final answer.

We use the same peak and minimum learning rates as in the annealing phase, with a shorter warmup of 100 steps followed by cosine decay.

\noindent\begin{minipage}{\linewidth}
\captionsetup{type=table,position=top,skip=5pt}
\caption{Training hyperparameters for LOGOS~v1.5. Minimum learning rates exclude warmup.}
\label{tab:logos-training-config}
\centering\small
\setlength{\tabcolsep}{5pt}\renewcommand{\arraystretch}{1.18}
\begin{tabularx}{\linewidth}{@{}l*{3}{>{\centering\arraybackslash}X}@{}}
\toprule
\textbf{Setting} & \textbf{Main CPT} & \textbf{Annealing} & \textbf{Post-training}\\
\midrule
Global batch size & 256 & 256 & 256\\
Maximum sequence length & 32,768 & 32,768 & 32,768\\
Optimizer & AdamW & AdamW & AdamW\\
Peak learning rate & $1\times 10^{-5}$ & $1\times 10^{-5}$ & $1\times 10^{-5}$\\
Minimum learning rate & $1\times 10^{-5}$ & $1\times 10^{-6}$ & $1\times 10^{-6}$\\
Learning rate schedule & Constant & Cosine & Cosine\\
Warmup steps & 1,000 & 1,000 & 100\\
Training precision & BF16 & BF16 & BF16\\
Maximum training steps & 100,000 & 21,000 & \textemdash\\
Training epochs & \textemdash & \textemdash & 1\\
\bottomrule
\end{tabularx}
\end{minipage}

\endgroup

%% file: LOGOS/appendix_attention.tex
\subsection{Measuring Attention during CDR-H3 Generation}
\label{app:cdr102-attention}

\paragraph{Target positions.}
In case CDR102 (Section~\ref{sec:cdr-attention}), CDR-H3 spans residues 97--111 of the 225-residue generated heavy chain (one-based, inclusive). These residues correspond to eight model tokens. Let $R$ denote their positions in the complete 920-token context. Because the model predicts token $t$ from position $t-1$, we extract the attention row at $t-1$ for each $t\in R$.

\paragraph{Attention extraction.}
We record queries and keys after the model's native normalization and rotary position encoding, together with the attention mask used in the forward pass. For layer $\ell$ and head $h$, we recompute the attention weights in FP32 in a separate calculation, leaving the output of the native scaled dot-product attention operation~\citep{vaswani2017attention} unchanged.
\[
  A^{(\ell,h)}
  =\mathrm{softmax}\Biggl(
    \frac{Q^{(\ell,h)}(K^{(\ell,h)})^{\top}}{\sqrt{d_k}}+M
  \Biggr).
\]
Here $d_k$ is the key dimension, $M$ is the causal mask, and the softmax runs over key positions. We analyze the ten full-attention layers with zero-based indices $\mathcal{L}=\{3,7,11,15,19,23,27,31,35,39\}$. We exclude the 30 Gated DeltaNet (GDN) layers~\citep{yang2025gated}.

\paragraph{Averaging and visualization.}
For each context token $j$, we take the arithmetic mean over all target prediction positions, all $H=16$ heads in each full-attention layer, and all layers in $\mathcal{L}$.
\[
  S_R(j)=\frac{1}{|\mathcal{L}|H|R|}
          \sum_{\ell\in\mathcal{L}}\sum_{h=1}^{H}\sum_{t\in R}
          A^{(\ell,h)}_{t-1,j}.
\]
Each score averages $10\times16\times8=1{,}280$ attention rows from a single example. Figure~\ref{fig:cdr102-attention}(a) displays the prompt portion of this vector. For Figure~\ref{fig:cdr102-attention}(c), we assign each of the 278 antigen residues the score of its prompt token. We display the same scores along the sequence and on the predicted protein structure. The color scale reports attention per token as a percentage and saturates at $0.09\%$. Adjacent residues encoded by one token therefore do not constitute independent attention measurements.

%% file: LOGOS/appendix_key_nodes.tex
\subsection{Gradient-Based Selection of Key Nodes}
\label{app:key-node-maps}

\paragraph{Prediction targets and loss.}
We randomly sampled 680 examples across three tasks. For antigen-conditioned CDR design, we score each complementarity-determining region (CDR) separately, giving three targets (CDR1, CDR2, and CDR3). The other two targets are the entire chain for full antibody generation and the SMILES string for ligand generation conditioned on a protein pocket.

For each example $i$, we replay the first response from \LOGOSv{} under teacher forcing. Let $x_i$ denote the full replay sequence. For target $a$, $T_{ia}$ contains the positions of generated tokens that fall entirely within the target span. The mean cross-entropy under model parameters $\theta$ is
\[
  \mathcal{L}_{ia}=-\frac{1}{|T_{ia}|}
  \sum_{t\in T_{ia}}\log p_{\theta}(x_{it}\mid x_{i,<t}).
\]
The prompt and earlier tokens outside the span provide context but contribute no direct loss.

\paragraph{Candidate nodes and parameter attribution.}
Across 40 decoder layers, we define 16,360 disjoint parameter groups, or nodes. These comprise 10,240 routed experts (256 per layer) and 6,120 groups from the Q, K, V, O, Z, A, and B projections. They cover 95.41\% of the model parameters. A node $u$ is identified by its layer, component type, and index within that type. Let $P_u$ be its set of parameter indices. The gradient $\times$ weight score in Section~\ref{sec:task-parameter-attribution} is
\[
  m_{iau}=\sum_{j\in P_u}\left|\theta_j\frac{\partial\mathcal{L}_{ia}}{\partial\theta_j}\right|.
\]
Taking absolute values before summation prevents cancellation across parameters. We use the sum directly, without dividing by node size or applying additional weights for expert routing frequency.

\paragraph{Aggregation across source groups.}
To limit the influence of near duplicates, we connect two source sequences if their edit distance is at most 10\% of the length of the longer sequence. Each connected component forms a source group. For target $a$ and node $u$, let $I_{gau}$ index the valid examples in group $g$ and $G_{au}$ contain the groups with at least one such example. The target-level score is the mean of the group averages,
\[
  S_{au}=\frac{1}{|G_{au}|}\sum_{g\in G_{au}}
  \frac{1}{|I_{gau}|}\sum_{i\in I_{gau}}m_{iau}.
\]
For CDR1, the 196 examples form 65 source groups, each contributing equally to the final score.

\paragraph{Key node selection.}
Node sizes and score distributions vary by component type. For each target $a$ and type $r$, we rank nodes across all layers by $S_{au}$. Let $e_{ar}$ denote the score at the elbow of the ranked curve. We use twice this score as an empirical threshold. With $r(u)$ denoting the type of node $u$, we define
\[
  \tau_{ar}=2e_{ar},\qquad
  \boxed{\mathcal K_a=\left\{u\mid S_{au}\geq\tau_{a,r(u)}\right\}}.
\]

\paragraph{Overlap across targets.}
For each pair, we divide the size of the intersection of the two selected sets by the size of their union. We average these Jaccard similarities within each comparison group, giving each pair equal weight. Restricting both sets to routed experts yields means of 59.9\% among CDR targets, 50.5\% between CDR targets and the full chain, and 17.4\% between antibody and ligand targets.

\clearpage
\paragraph{Parameter coverage and node maps.}
The CDR3 set contains fewer nodes than the CDR1 set but includes more experts and covers a slightly larger share of model parameters (Table~\ref{tab:key-node-coverage}). Of the 424 nodes selected for exactly one target, 219 were selected for ligand generation (Figure~\ref{fig:atlas-union}).

Selected experts cluster in layers 22--27 for all five targets. Within layer~27, nearly all Q projection groups are selected for ligand generation (Figure~\ref{fig:atlas-full-ligand}(b)), compared with fewer than half for each antibody target (Figures~\ref{fig:atlas-cdr}(a)--(c) and~\ref{fig:atlas-full-ligand}(a)).

\begin{table}[H]
\centering
\caption{\textbf{Node counts and parameter coverage by prediction target.} Experts are a subset of the selected nodes. The union counts each node once. Model size includes the embeddings and vision components and excludes the multi-token prediction module.}
\label{tab:key-node-coverage}
\small
\setlength{\tabcolsep}{4pt}
\begin{tabular*}{\linewidth}{@{\extracolsep{\fill}}lrrrr@{}}
\toprule
Target & Nodes & Experts & Parameters (M) & Model share \\
\midrule
CDR1 & 466 & 307 & 1,020.36 & 2.906\% \\
CDR2 & 385 & 263 & 865.15 & 2.464\% \\
CDR3 & 454 & 321 & 1,052.05 & 2.997\% \\
Full antibody & 554 & 414 & 1,351.17 & 3.849\% \\
Ligand & 404 & 269 & 916.24 & 2.610\% \\
\midrule
Union & 959 & 686 & 2,258.80 & 6.434\% \\
\bottomrule
\end{tabular*}
\end{table}

\begingroup
\begin{figure}[H]
\centering
\includegraphics[width=\linewidth]{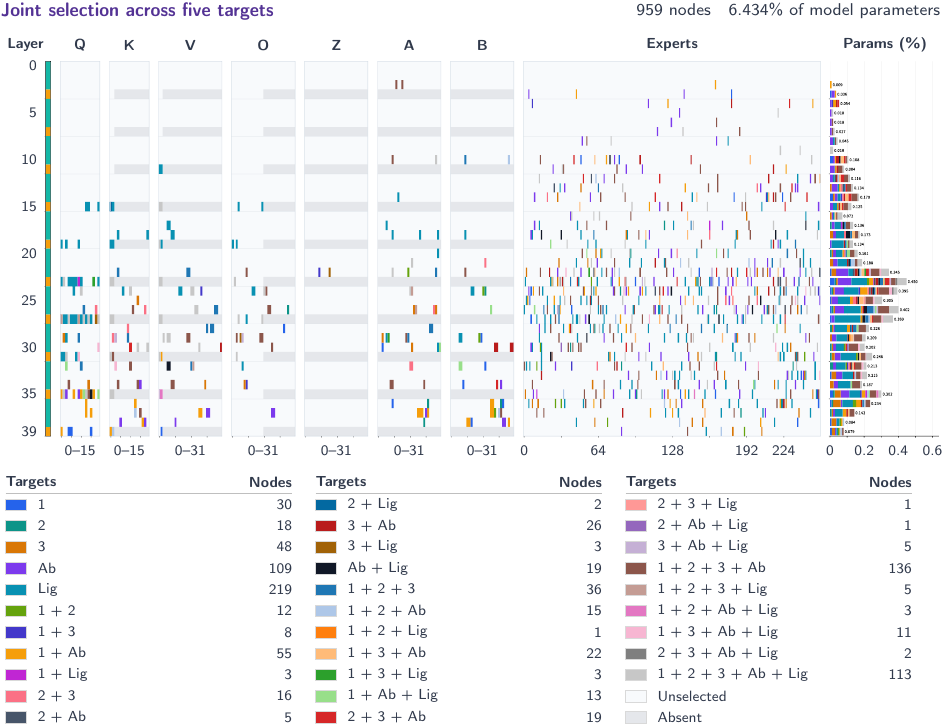}
\caption{\textbf{Joint map of the 959 key nodes.} Colors identify the exact set of targets for which a node is selected. The labels 1, 2, 3, Ab, and Lig denote CDR1, CDR2, CDR3, the full antibody, and the ligand, respectively. Each row represents a layer. The bars at right show the share of model parameters in selected nodes in that layer.}
\label{fig:atlas-union}
\end{figure}

\clearpage
\begin{figure}[H]
\centering
\includegraphics[width=\linewidth]{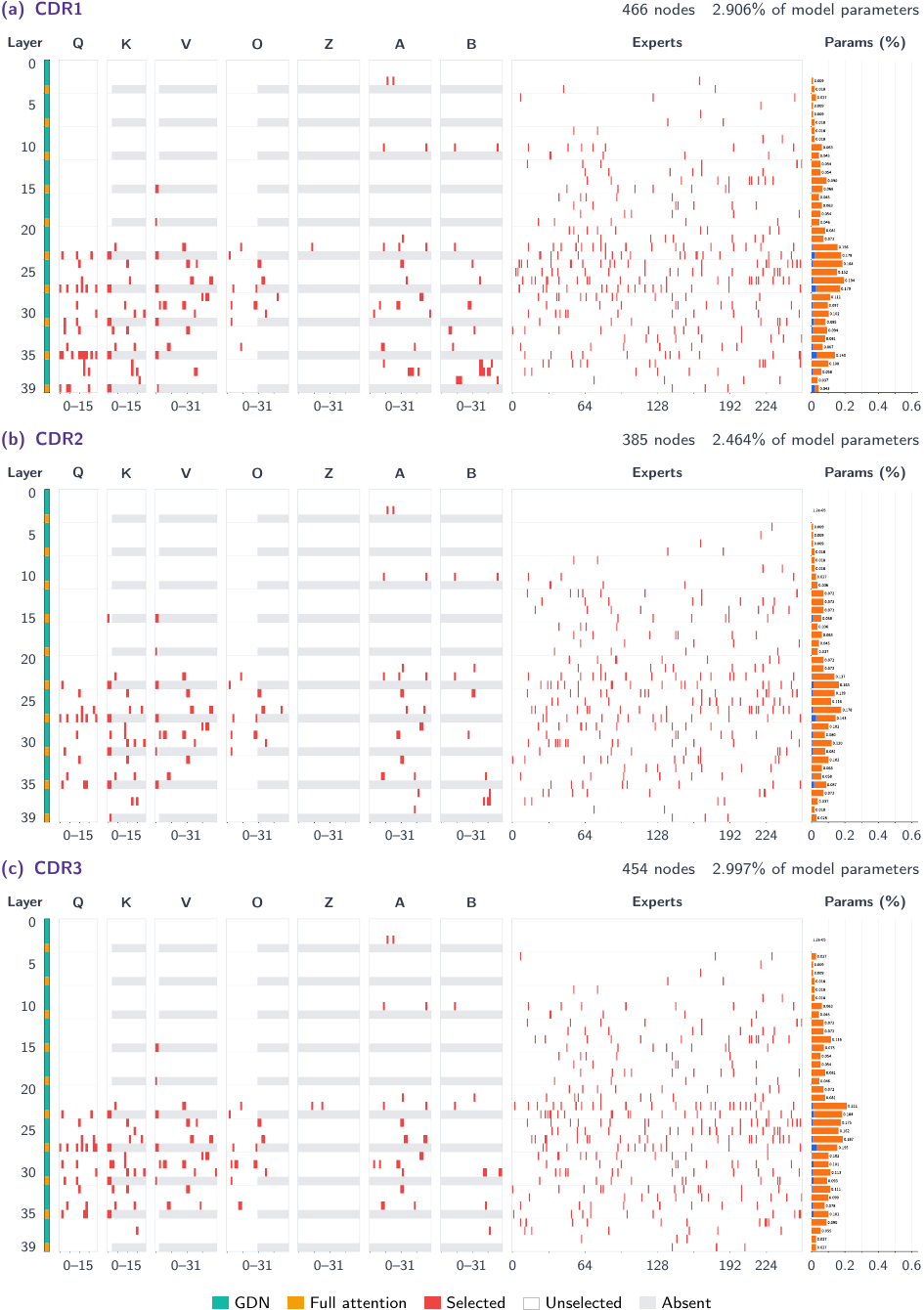}
\caption{\textbf{Key nodes for CDR completion.} \textbf{(a)} CDR1. \textbf{(b)} CDR2. \textbf{(c)} CDR3. On the shared grid, red marks selected nodes regardless of score and gray marks absent nodes. For each layer, the bars show selected attention/GDN projections (blue) and MoE experts (orange) as percentages of all model parameters.}
\label{fig:atlas-cdr}
\end{figure}

\clearpage
\begin{figure}[H]
\centering
\includegraphics[width=\linewidth]{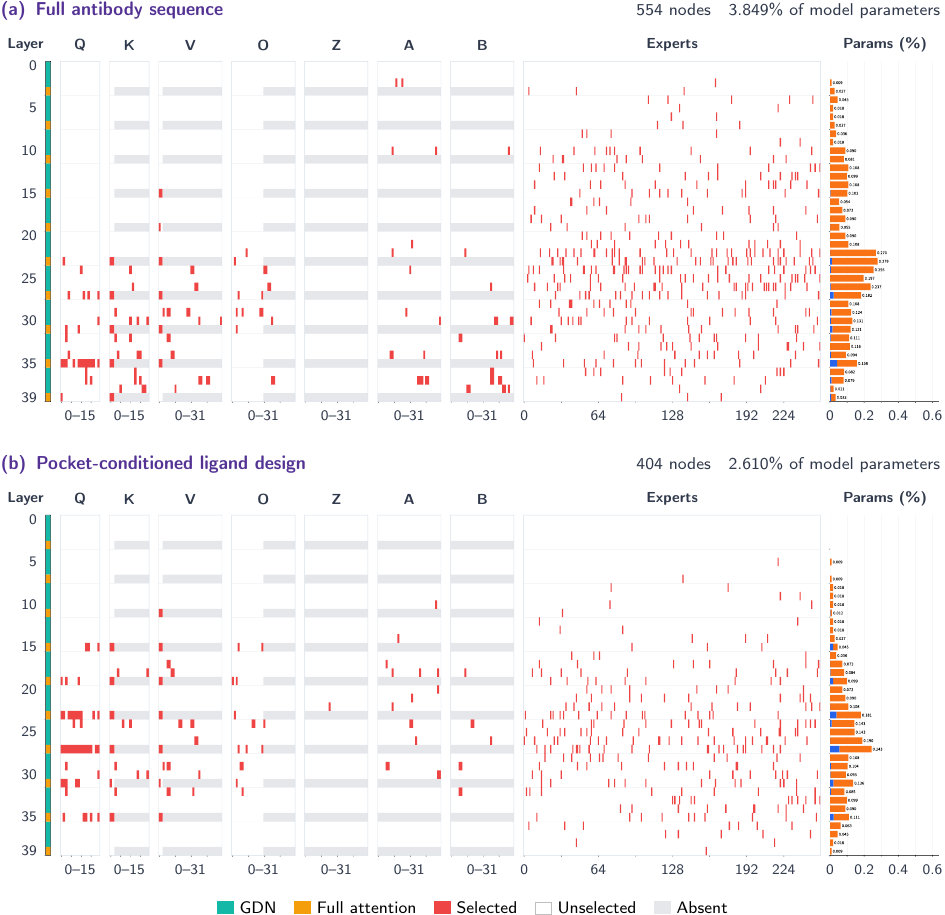}
\caption{\textbf{Key nodes for full antibody and ligand generation.} \textbf{(a)} Full antibody sequence. \textbf{(b)} Pocket-conditioned ligand design. Columns index nodes within each component type. The bars at right show the parameters selected in each layer as a percentage of all model parameters. Blue denotes attention and GDN projection groups (Q, K, V, O, Z, A, and B), and orange denotes routed MoE experts. Cell widths are independent of node size.}
\label{fig:atlas-full-ligand}
\end{figure}
\endgroup